\pdfoutput=1
\documentclass[letterpaper]{article}
\usepackage{aaai2027}
\usepackage[hyphens]{url}
\usepackage{graphicx}
\usepackage{natbib}
\usepackage{caption}
\usepackage{booktabs}
\usepackage{amsmath}
\usepackage{amssymb}
\usepackage{listings}

\newcommand{\promptheading}[1]{%
  \par\smallskip
  \noindent\textbf{#1}\par
  \nobreak\vspace{2pt}%
}

\usepackage{threeparttable}
\usepackage{tablefootnote}
\title{VERDICT: Unleashing Cross-Method Complementarity for \\Spatio-Temporal Video Grounding through Debate}
\author{
    Tao Shen\textsuperscript{\rm 1},
    Minghang Zheng\textsuperscript{\rm 1},
    Junyang Wang\textsuperscript{\rm 1},
    Jingli Wei\textsuperscript{\rm 1},
    Hongyi Yang\textsuperscript{\rm 1},
    Yang Liu\textsuperscript{\rm 1,\rm 2}\thanks{Corresponding author}
}
\affiliations{
    \textsuperscript{\rm 1}Wangxuan Institute of Computer Technology, Peking University, Beijing, China\\
    \textsuperscript{\rm 2}
    State Key Laboratory of General Artificial Intelligence, Peking University, Beijing, China
    \\
    \{tao\_shen, junyangwang, jingliwei, hyyang25\}@stu.pku.edu.cn, \{minghang, yangliu\}@pku.edu.cn
}
\begin{document}
\maketitle
\begin{abstract}
Spatio-temporal video grounding (STVG) aims to localize the spatio-temporal tube in a video according to a given natural language query. Existing research has primarily focused on improving individual STVG models. However, different methods often exhibit complementary strengths and weaknesses due to distinct modeling paradigms, resulting in diverse predictions. This naturally raises an alternative question: instead of developing yet another stronger model, can we better exploit complementary predictions from existing methods? While prediction ensemble provides a natural starting point, conventional aggregation strategies, such as majority voting or score averaging, apply fixed rules to every sample, ignoring that predictor reliability varies across videos and scenes. Structured debate offers a sample-adaptive alternative, but generic timestamp-level debate is poorly suited to STVG: its decision space is restricted to candidate endpoints, free-form evidence is often unverifiable and dominated by explicit action cues, and holistic judges struggle to assess both visual faithfulness and decision relevance. To overcome these challenges, we propose \textbf{V}erified \textbf{E}vidential \textbf{R}easoning over \textbf{D}isputed \textbf{I}ntervals for \textbf{C}ollaborative Spatio-\textbf{T}emporal Video Grounding (VERDICT), a training-free debate framework for adaptively aggregating heterogeneous STVG predictions. Given multiple temporal predictions, Consensus-Aware Region Decomposition (CARD) partitions the video into consensus, disputed, and irrelevant regions and divides disputed regions into short clips for local include-or-exclude decisions. For each clip, Multi-Perspective Evidential Debate (MED) uses visual prompts to elicit evidence for and against inclusion from three core perspectives---Entity, Action, and Continuity. Finally, R$^2$ Scoring evaluates each argument in terms of Reliability and Relevance, suppresses unsupported or irrelevant evidence, and aggregates verified arguments to refine temporal boundaries and produce the final spatio-temporal tube. Experiments on HC-STVG and VidSTG demonstrate that VERDICT outperforms both the constituent methods and conventional ensemble strategies across diverse method combinations, validating its robustness and generality.
\end{abstract}

\begin{links}
    \link{Code}{https://github.com/oceanflowlab/VERDICT}
\end{links}

\begin{figure}[!t]
    \centering
    \includegraphics[width=\columnwidth]{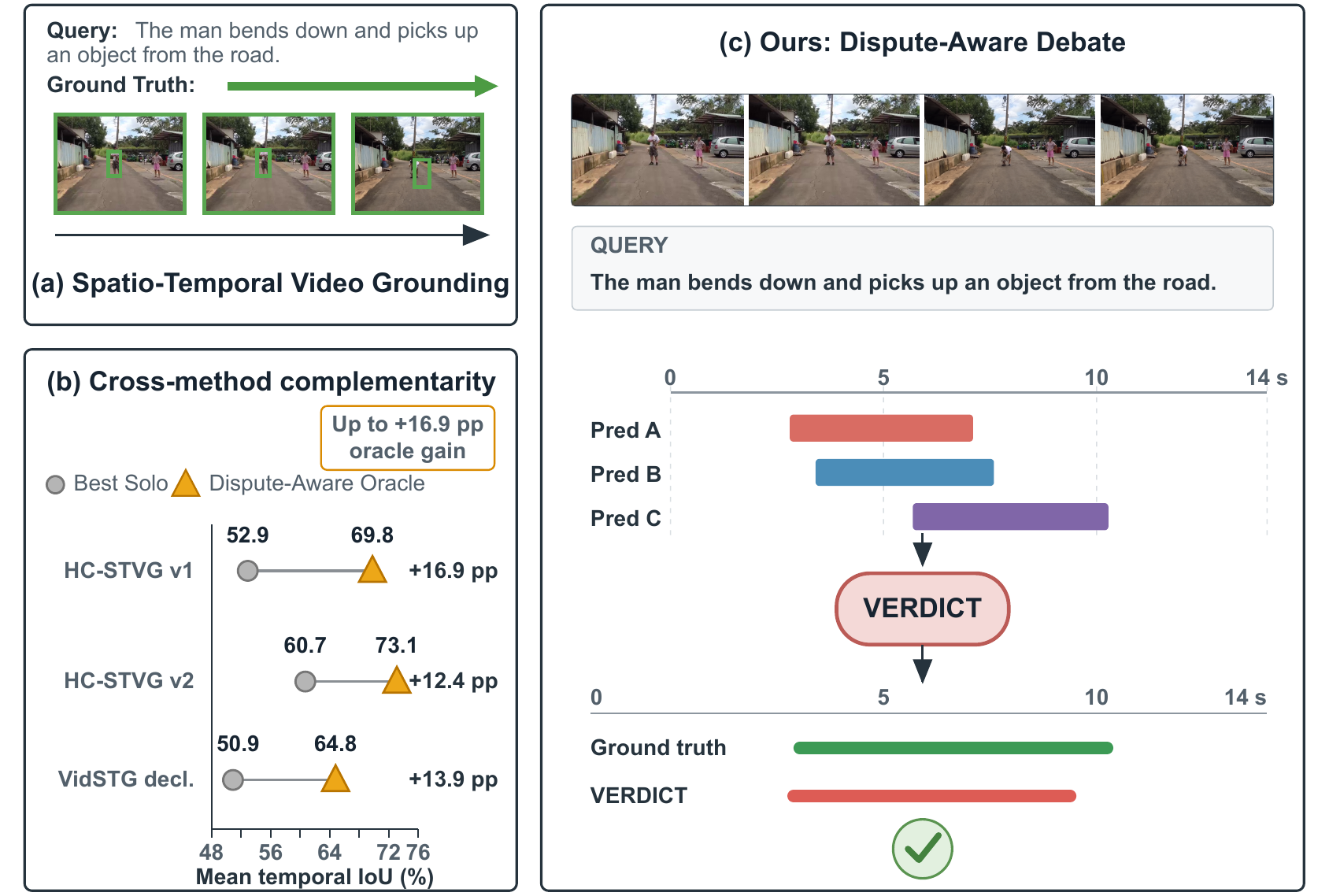}
    \caption{\textbf{Overview of STVG and VERDICT.} (a) STVG localizes query-referred temporal extent and spatial trajectory. (b) Dispute-Aware Oracle outperforms the strongest input on all benchmarks. (c) VERDICT aggregates complementary predictions via structured evidential debate.}
    \label{fig:teaser}
\end{figure}

\section{Introduction}
\label{sec:introduction}
Spatio-temporal video grounding (STVG) aims to localize the temporal extent and spatial trajectory of a target entity in an untrimmed video given a natural-language query as illustrated in Fig.~\ref{fig:teaser}(a). It has broad application potential in video retrieval, surveillance analysis, and human--computer interaction. Existing STVG research focuses on improving individual models~\cite{cgstvg,tastvg}. However, because methods vary in processing pipelines, model architectures, and parameter configurations, they often develop distinct video understanding preferences and boundary biases, leading to diverse predictions and complementary error patterns on the same video--query pair. As shown in Fig.~\ref{fig:teaser}(b), the Dispute-Aware Oracle\footnote{Using ground-truth annotations, the oracle finds the highest-tIoU interval by adjusting boundaries only within proposal-induced disputed regions. We pair TA-STVG~\cite{tastvg} with STCAT~\cite{stcat} on
HC-STVG v1~\cite{tang2021human} and VidSTG~\cite{zhang2020where},
and with TubeDETR~\cite{tubedetr} on HC-STVG v2.} outperforms the strongest input, TA-STVG, by 12.4--16.9 m\_tIoU points across three benchmarks, highlighting the potential for cross-method temporal refinement. Nevertheless, existing studies largely optimize individual models in isolation, leaving how to exploit such complementarity underexplored.

\begin{figure*}[t]
    \centering
    \includegraphics[width=\textwidth]{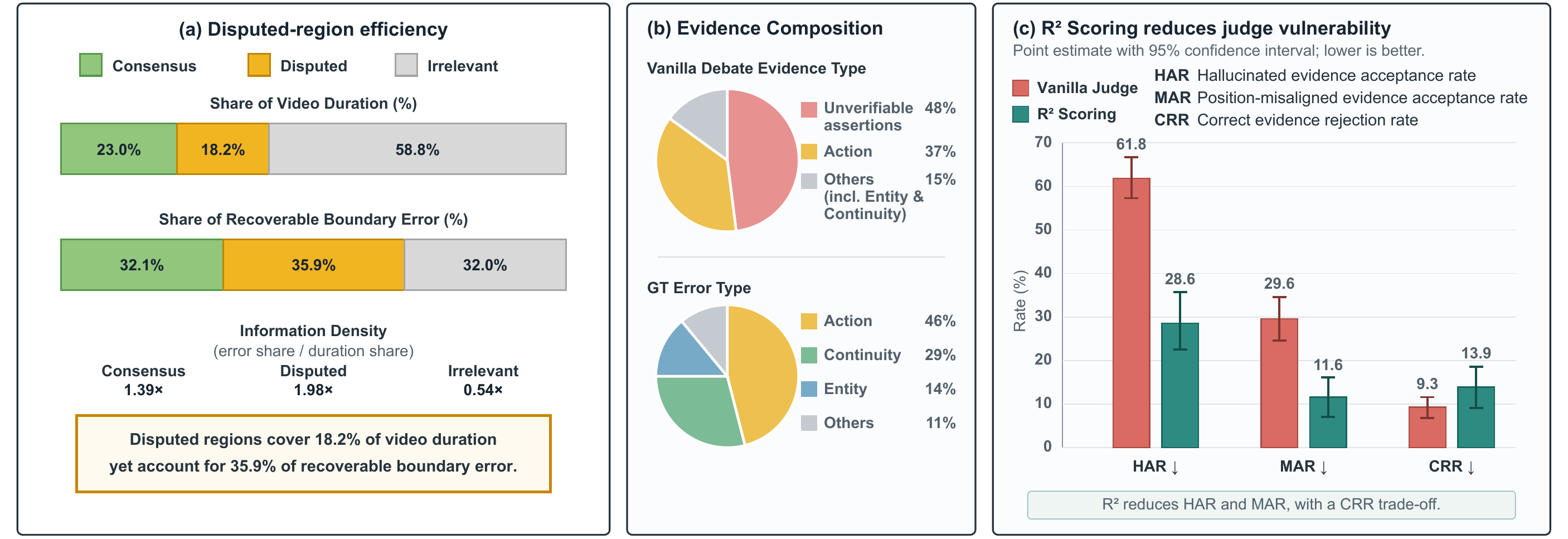}
    \caption{\textbf{Motivating analyses on HC-STVG v1 using STCAT and TA-STVG.} (a) Where is boundary information concentrated? A region's information density is its share of recoverable boundary error divided by its share of video duration. Recoverable error is the best input's temporal error that an oracle can correct within the region. (b) Does free-form debate produce evidence matching the actual error causes? We compare Vanilla Debate arguments with the GT-aware error annotated by Gemini-3.1-Pro for disputed clips. (c) Can R$^2$ Scoring improve evidence evaluation? For each of 1,000 randomly sampled 2-second clips, we construct four evidence items (two correct, one hallucinated, one position-misaligned). Vanilla Judge scores each item directly, while R$^2$ Scoring assesses its reliability and relevance separately. HAR and MAR measure how often hallucinated and position-misaligned items, respectively, are accepted. CRR measures how often correct items are rejected.}
    \label{fig:motivation}
\end{figure*}

A straightforward solution is to aggregate predictions through voting~\cite{wang2023selfconsistency,nguyenmau2024enhancing}, interval averaging, or heuristic rules. However, these fixed, geometry-based strategies treat all samples alike and may override a correct minority prediction. They can neither determine which prediction is more trustworthy for a given video--query pair nor explain why predictions disagree. In contrast, multi-agent debate~\cite{du2024multiagent,liang2024mad} offers a sample-adaptive alternative by allowing participants to compare and challenge the evidence for competing proposals. In a natural implementation for STVG, which we call \textbf{Vanilla Debate}, each participant freely defends one complete upstream interval using video evidence. A judge then selects the final start and end from the candidate endpoints. However, it does not reliably exploit cross-method complementarity: on HC-STVG v1 using STCAT and TA-STVG, Vanilla Debate achieves only 51.93\% m\_tIoU, 0.96 points below the stronger input. To understand this degradation, we identify three task-specific challenges arising from timestamp-level decisions, free-form evidence construction, and holistic judgment.

First, \textbf{timestamp-level debate has a restricted and ambiguous decision space}. Vanilla Debate selects boundaries only from pooled candidate endpoints. When the true boundary falls between two endpoints, one choice over-includes irrelevant content while the other omits valid content. Frame-level evidence can expose both errors, but deciding which endpoint is less erroneous requires resolving the intervening region. Applying fine-grained reasoning throughout the video to evaluate all possible boundaries, however, is inefficient and introduces noise from irrelevant regions. STVG therefore needs a decision space supporting finer-grained boundary refinement while concentrating on informative regions to retain a high recovery ceiling at lower cost.

Second, \textbf{free-form debate often lacks verifiable and diverse evidence}. As shown in Fig.~\ref{fig:motivation}(b), 48\% of Vanilla Debate arguments are unverifiable assertions without concrete visual observations, such as ``this timestamp marks the natural endpoint of the action'', thus hindering reliable verification. Moreover, action cues account for 37\% of all arguments, far exceeding the 15\% for all other verifiable cues combined and markedly differing from the more diverse GT-aware reference distribution. In particular, implicit evidence not directly stated in the query, such as temporal continuity and interaction relations, is largely absent. Free-form debate therefore produces evidence that is both difficult to verify and too narrow to support reliable boundary decisions.

Third, \textbf{LLM-as-a-Judge struggles to jointly assess visual faithfulness and decision relevance}. LLM judges may favor stylistic quality over factual correctness~\cite{feuer2025style}. In multimodal reasoning, a plausible answer may rest on unverified visual assumptions~\cite{lei2026eva}, and judges may struggle to ground their decisions in visual evidence~\cite{kumar2026mj1}. In STVG, a participant defending an incorrect prediction may generate a fluent and seemingly reasonable argument unsupported by the video, or cite a visually correct observation that fails to logically support the corresponding position. As shown in Fig.~\ref{fig:motivation}(c), a vanilla judge incorrectly accepts 61.8\% of hallucinated evidence and 29.6\% of position-misaligned evidence, revealing the limitations of holistic evidence evaluation.

To address these challenges, we propose \textbf{V}erified \textbf{E}vidential \textbf{R}easoning over \textbf{D}isputed \textbf{I}ntervals for \textbf{C}ollaborative Spatio-\textbf{T}emporal Video Grounding (VERDICT), a structured evidential debate framework that adaptively aggregates predictions from independently developed STVG methods as shown in Fig.~\ref{fig:teaser}(c). First, to overcome the limited timestamp-level decision space, \textbf{Consensus-Aware Region Decomposition (CARD)} partitions the video into consensus, disputed, and irrelevant regions and focuses reasoning on disputed regions, where information density is highest as shown in Fig.~\ref{fig:motivation}(a). Clip-level include-or-exclude decisions refine boundaries beyond candidate endpoints, raising the oracle m\_tIoU ceiling from 61.8\% to 69.8\%. Second, to elicit verifiable and diverse evidence, \textbf{Multi-Perspective Evidential Debate (MED)} replaces free-form arguments with structured observations from the core perspectives of Entity, Action, and Continuity. Finally, to improve evidence evaluation, \textbf{R$^2$ Scoring} assesses each observation from two complementary dimensions: \textit{Reliability} of visual support and \textit{Relevance} to the proposed boundary decision. Their combination suppresses unsupported or decision-irrelevant arguments, enabling more reliable grounding. As shown in Fig.~\ref{fig:motivation}(c), R$^2$ Scoring reduces the acceptance rate for hallucinated evidence from 61.8\% to 28.6\% and for position-misaligned evidence from 29.6\% to 11.6\%.

Our main contributions are summarized as follows:
\begin{itemize}
    \item We empirically analyze cross-method complementarity and the limitations of generic debate in STVG, revealing substantial potential for temporal refinement and motivating localized, structured, and verified reasoning.
    \item We propose VERDICT, a training-free structured evidential debate framework for aggregating heterogeneous STVG predictions. It reformulates boundary refinement in disputed regions as clip-level include-or-exclude decisions, constructs multi-perspective visual evidence, and evaluates each observation for reliability and relevance.
    \item Across diverse model combinations on HC-STVG and VidSTG, VERDICT consistently outperforms its constituent models and representative aggregation baselines.
\end{itemize}

\section{Related Work}
\paragraph{Spatio-Temporal Video Grounding.}
STVG approaches can be categorized into fully supervised, weakly supervised, and training-free methods. Fully supervised STVG methods learn from densely annotated video--query pairs~\cite{tubedetr,stcat,lin2023collaborative,cgstvg,tastvg,scanfocus}. Advances in fine-grained multimodal understanding have extended MLLMs from coarse semantic recognition to precise spatio-temporal localization~\cite{peng2026finegrained}. Recent work adapts these models to STVG~\cite{llavast,spacevllm,bridgestg}. Weakly supervised methods reduce the need for dense tube annotations by exploiting coarser video--text supervision~\cite{vtp,stpro}. Training-free approaches employ general-purpose MLLMs and visual tools without task-specific training~\cite{omniground,astg,yang2025unleashing}. Despite these advances, existing methods primarily focus on improving individual grounding pipelines. In contrast, VERDICT performs training-free aggregation of predictions from independently developed STVG methods to exploit cross-method complementarity.

\paragraph{Multi-model Prediction Aggregation.}
Exploiting complementary predictions has been explored across various tasks. Likelihood Composition~\cite{zhao2024likelihood} aggregates the likelihood distributions of heterogeneous MLLMs. In object detection, Weighted Boxes Fusion~\cite{solovyev2021weighted} fuses overlapping detections through confidence-weighted coordinate averaging. In thermal infrared tracking, \citet{li2025adaptive} adaptively coordinate foreground and background trackers to exploit complementary target appearance and contextual cues. More closely related to our work, \citet{zeng2025distime} construct InternVid-TG by selecting the temporal proposal with the highest video--text similarity among predictions from three grounding models. However, selecting one proposal may discard complementary boundary estimates. VERDICT therefore examines visual evidence in disputed regions to determine which portions belong to the target event.

\paragraph{Multi-Agent Debate.}
In question answering, agreement across reasoning paths can help identify the correct answer~\cite{lyu2025multipath,wang2023selfconsistency}. When answers differ, multi-agent debate enables LLM agents to exchange and critique rationales~\cite{du2024multiagent,liang2024mad}. In multimodal settings, \citet{adhikari2025debating} let sighted VLM experts debate candidate answers before a text-only judge, while DART~\cite{sivakumaran2026dart} uses disagreement among visual agents to recruit specialized tools. These methods primarily use debate to choose among discrete answer-level hypotheses. STVG aggregation, however, cannot be reduced to selecting from candidate endpoints. When the true boundary lies between two endpoints, one choice over-includes irrelevant frames while the other omits valid frames. VERDICT therefore decomposes disputed regions into clips and reformulates boundary selection as local include-or-exclude decisions, supported by structured multi-perspective evidence separately evaluated for visual faithfulness and decision relevance. To our knowledge, VERDICT is the first evidential debate framework for aggregating predictions from independently developed STVG methods.

\begin{figure*}[t]
    \centering
    \includegraphics[width=\textwidth]{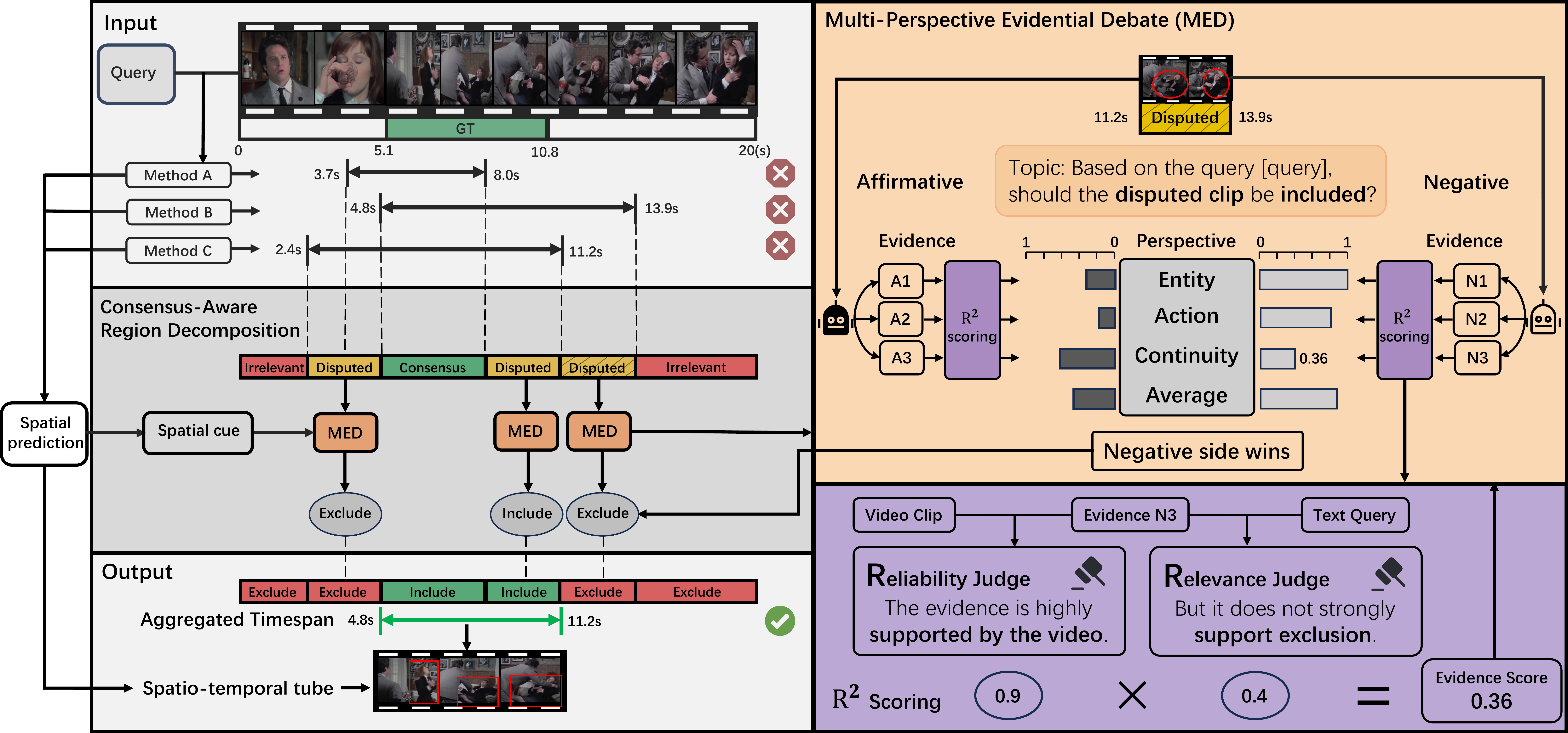}
    \caption{\textbf{Overview of the VERDICT pipeline.} Given multiple temporal predictions, CARD decomposes the video into consensus, disputed, and irrelevant regions and partitions disputed regions into clips for local include-or-exclude decisions. MED constructs affirmative and negative evidence from Entity, Action, and Continuity perspectives, while R$^2$ Scoring evaluates each piece of evidence for reliability and relevance. The verified decisions reconstruct the temporal interval and generate the final spatio-temporal tube.}
    \label{fig:framework}
\end{figure*}

\section{Method}

\subsection{Overview}
Given an untrimmed video $V=\{I_t\}_{t=1}^{T}$ and a referring expression $Q$, spatio-temporal video grounding (STVG) aims to predict a temporal interval $\hat{C}=[\hat{s},\hat{e}]$ and its corresponding subject tube $\hat{\mathcal{B}}$. VERDICT takes the temporal intervals predicted by $K$ frozen upstream methods as proposals:
\begin{equation}
\mathcal{C}=\{C_k=[s_k,e_k]\}_{k=1}^{K}.
\label{eq:proposal_set}
\end{equation}
These intervals provide complementary boundary hypotheses. As illustrated in Fig.~\ref{fig:framework}, VERDICT reconciles them in three stages, each addressing a challenge identified in Sec.~\ref{sec:introduction}.

First, to refine boundaries beyond proposal endpoints without reasoning over the entire video, \textbf{Consensus-Aware Region Decomposition (CARD)} focuses on regions where the proposals disagree. As shown in Fig.~\ref{fig:motivation}(a), these disputed regions have the highest information density. CARD divides them into short clips for local include-or-exclude decisions, as shown in the gray panel of Fig.~\ref{fig:framework}.

Second, to elicit verifiable and diverse evidence, \textbf{Multi-Perspective Evidential Debate (MED)} asks both sides to examine each disputed clip using the query and visually prompted frames. In the orange panel, the affirmative side argues for inclusion and the negative side for exclusion. Each side cites one observation per perspective---Entity (A1, N1), Action (A2, N2), and Continuity (A3, N3).

Finally, to reduce the influence of hallucinated or position-misaligned evidence, \textbf{R$^2$ Scoring} separately assesses the \textit{Reliability} and \textit{Relevance} of each evidence item and uses their product as its score, as shown in the purple panel for N3. We then average the evidence scores for each side and include the clip only if the affirmative side scores higher. The resulting clip decisions guide the reconstruction of $\hat{C}$. Restricting the upstream spatial track to $\hat{C}$ yields $\hat{\mathcal{B}}$.

\subsection{Consensus-Aware Region Decomposition}

\paragraph{Debate Region Selection.}
To identify \emph{where} debate is most informative for boundary refinement, we group timestamps by proposal coverage. Those covered by all proposals form the \emph{consensus region}, while those covered by some but not all form the \emph{disputed region}:
\begin{equation}
\begin{aligned}
\mathcal{R}_{\mathrm{con}} &=\bigcap_{k=1}^{K}C_k, \qquad
\mathcal{R}_{\mathrm{dis}} &=\left(\bigcup_{k=1}^{K}C_k\right)\setminus \mathcal{R}_{\mathrm{con}}.
\end{aligned}
\label{eq:partition}
\end{equation}
Uncovered timestamps form the \emph{irrelevant region}.

We define the \emph{information density} of each region type as its share of recoverable boundary error divided by its share of video duration. As shown in Fig.~\ref{fig:motivation}(a), disputed regions account for only 18.2\% of video duration but contain 35.9\% of the recoverable boundary error, yielding the highest information density. We therefore debate only $\mathcal{R}_{\mathrm{dis}}$, retain the consensus region, and exclude the irrelevant region.

\paragraph{Decision Granularity.}
A single decision may be too coarse when a disputed region straddles the true boundary, whereas frame-level reasoning is costly. We therefore use short clips to balance precision and efficiency. We first split $\mathcal{R}_{\mathrm{dis}}$ at proposal endpoints to obtain intervals of constant proposal coverage. We then cut each interval every $w$ seconds from its left endpoint, yielding $N$ clips:
\begin{equation}
\mathcal{P}=\{c_i=[u_i,v_i]\}_{i=1}^{N}, \qquad v_i-u_i\leq w.
\label{eq:disputed_clips}
\end{equation}
Different decisions on adjacent clips allow a refined boundary to fall between proposal endpoints.

\subsection{Multi-Perspective Evidential Debate}

To determine whether a disputed clip $c\in\mathcal{P}$ belongs to the target event, MED asks the affirmative side to argue for inclusion and the negative side to argue for exclusion. Free-form debate, however, requires no concrete visual observations. As shown in Fig.~\ref{fig:motivation}(b), 48\% of Vanilla Debate arguments are unverifiable assertions, while explicit action cues dominate the remaining evidence. MED therefore specifies \emph{what evidence} each side must provide, requiring concrete, clip-specific visual observations from complementary perspectives.

\paragraph{Clip-Specific Query Construction.}
A short clip may depict only one sub-event in a compositional query $Q$, making the rest irrelevant to the local decision. Inspired by the sub-event decomposition in TFVTG~\cite{zheng2024tfvtg}, we construct clip-specific queries to guide the debate. A frozen MLLM decomposes $Q$ into sub-queries $q_j$ and localizes their temporal spans $S_j$ within each upstream proposal. If any span overlaps $c$, the sub-query with the greatest overlap becomes the clip-specific query $Q_c$:
\begin{equation}
Q_c=q_{j^\star}, \qquad
j^\star=\arg\max_j \frac{|c\cap S_j|}{|c|}.
\label{eq:clip_query}
\end{equation}

\paragraph{Multi-Perspective Evidence Generation.}
Our GT-aware analysis links boundary errors to misidentifying the target, misinterpreting its actions, or overlooking temporal continuity. Both sides therefore draw on three core perspectives. \textbf{Entity} examines the target's presence, identity, and relations. \textbf{Action} examines the action or state change specified by $Q_c$. Static cues alone may leave event boundaries ambiguous. \textbf{Continuity} therefore examines how the target's motion and activity evolve to determine whether the queried event extends into $c$. Adjacent clips may depict different sub-events of one event. We therefore generate and score evidence using $Q_{c,d}=Q$ for Continuity and $Q_{c,d}=Q_c$ otherwise.

For each perspective $d$, we uniformly sample frames from its temporal input. To distinguish the referred entity from others, we mark its available bounding boxes $b_t\in\mathbb{R}^{4}$ with red ellipses, yielding the prompted frames $V_c^{\circ}$. We implement $\mathcal{G}^{+}$ and $\mathcal{G}^{-}$ using the same frozen MLLM with distinct prompts to justify inclusion and exclusion, respectively:
\begin{equation}
o_{c,d}^{+}=\mathcal{G}^{+}(V_c^{\circ},Q_{c,d},d),\quad
o_{c,d}^{-}=\mathcal{G}^{-}(V_c^{\circ},Q_{c,d},d).
\label{eq:structured_evidence}
\end{equation}
Each $o_{c,d}^{\pm}$ links a visual observation to a local decision. For ``the man sits down,'' the affirmative side may argue, ``The marked man bends his knees and lowers himself onto the chair, so this clip should be included.''

\subsection{Reliability $\times$ Relevance (R$^2$) Scoring}

To determine \emph{how much weight to give each piece of evidence}, we must assess both its visual \textit{Reliability} and its \textit{Relevance} to the claimed position. As shown in Fig.~\ref{fig:motivation}(c), a holistic judge may accept unsupported observations or accurate ones that fail to support the claim. R$^2$ Scoring therefore evaluates each criterion separately for every observation from both sides.

Let $\mathcal{D}$ denote the set of evidence perspectives. For each disputed clip $c\in\mathcal{P}$, side $s\in\{+,-\}$, and perspective $d\in\mathcal{D}$, we implement two judging functions, $J_{\mathrm{vis}}$ and $J_{\mathrm{rel}}$, using the same frozen MLLM:
\begin{equation}
\begin{aligned}
r^{\mathrm{vis},s}_{c,d} &=J_{\mathrm{vis}} (o_{c,d}^{s};V_{c}^{\circ},Q_{c,d},s),\\
r^{\mathrm{rel},s}_{c,d} &=J_{\mathrm{rel}} (o_{c,d}^{s};Q_{c,d},s),\\
E_{c,d}^{s} &=r^{\mathrm{vis},s}_{c,d} r^{\mathrm{rel},s}_{c,d}.
\end{aligned}
\label{eq:evidence_score}
\end{equation}
$J_{\mathrm{vis}}$ checks whether the prompted frames support the observation, while the text-only $J_{\mathrm{rel}}$ checks whether the observation supports side $s$ given $Q_{c,d}$. Both scores lie in $[0,1]$, so their product cannot exceed the lower score, limiting the influence of evidence that fails either check. The supplementary material provides the generation and scoring prompts.

To give each perspective equal weight, we average the evidence scores for each side, yielding the affirmative score $a_c$ and the negative score $n_c$:
\begin{equation}
a_c=\frac{1}{|\mathcal{D}|}\sum_{d\in\mathcal{D}}E_{c,d}^{+}, \qquad n_c= \frac{1}{|\mathcal{D}|} \sum_{d\in\mathcal{D}}E_{c,d}^{-}.
\label{eq:side_scores}
\end{equation}
We include $c$ only if the affirmative score is higher:
\begin{equation}
\hat{y}(c)=
\begin{cases}
\textsc{include}, & a_c>n_c,\\
\textsc{exclude}, & a_c\leq n_c.
\end{cases}
\label{eq:debate_decision}
\end{equation}

\subsection{Final Tube Construction}

\paragraph{Temporal Boundary Reconstruction.}
Independent clip decisions may yield disjoint segments, whereas STVG requires a single continuous interval. We use the consensus region, supported by all proposals, as a natural starting point and extend it through consecutive \textsc{include} clips in both directions, stopping at the first gap or \textsc{exclude} decision on each side. If no consensus exists, we start from the proposal with the largest summed evidence margin $a_c-n_c$ over its disputed clips. To guard against premature termination caused by erroneous exclusions, we also retain the original proposals as candidates. We score candidates using clip evidence and, where applicable, proposal agreement. The highest-scoring interval gives $\hat{C}=[\hat{s},\hat{e}]$. Detailed selection rules are provided in the supplementary material.

\paragraph{Spatial Tube Construction.}
Our oracle analysis suggests greater cross-method complementarity in temporal boundaries than in spatial boxes. On HC-STVG v1 with TA-STVG and STCAT, a per-frame box oracle raises TA-STVG's m\_vIoU from 39.0\% to 41.2\% with its temporal interval fixed. A temporal-proposal oracle reaches 44.6\% with TA-STVG's boxes fixed. We therefore refine only the temporal extent and retain the upstream boxes.

If only one proposal covers frame $I_t$, we use its box $b_t$. Where proposals overlap, we use a source fixed in advance for each input combination, e.g., TA-STVG for the pair above. Let $\mathcal{B}$ denote the resulting spatial track and $\tau_t$ the timestamp of frame $I_t$. Restricting $\mathcal{B}$ to $\hat{C}$ gives the final tube:
\begin{equation}
\hat{\mathcal{B}} = \{(\tau_t,b_t)\in\mathcal{B}\mid \hat{s}\leq\tau_t\leq\hat{e}\}.
\label{eq:final_tube}
\end{equation}

\begin{table*}[t]
\centering
\small
\newcommand{\gainfont}{\small}
\newcommand{\metric}[1]{{\small #1}}
\setlength{\tabcolsep}{0.5pt}
\newcommand{\scorewithgain}[3][1.2pt]{%
  \vtop{\offinterlineskip
    \halign{\hfil##\hfil\cr
      \textbf{#2}\cr
      \noalign{\kern#1}%
      {\gainfont (#3)}\cr}}}
\begin{tabular*}{\textwidth}{@{\extracolsep{\fill}}l*{4}{c}@{\hspace{4pt}}*{4}{c}@{\hspace{4pt}}*{4}{c}@{}}
\toprule
Method & \multicolumn{4}{c}{HC-STVG v1} & \multicolumn{4}{c}{HC-STVG v2} & \multicolumn{4}{c}{VidSTG (Decl.)} \\
\cmidrule(lr){2-5}\cmidrule(lr){6-9}\cmidrule(lr){10-13}
 & \metric{m\_tIoU} & \metric{m\_vIoU} & \metric{vIoU@0.3} & \metric{vIoU@0.5} & \metric{m\_tIoU} & \metric{m\_vIoU} & \metric{vIoU@0.3} & \metric{vIoU@0.5} & \metric{m\_tIoU} & \metric{m\_vIoU} & \metric{vIoU@0.3} & \metric{vIoU@0.5} \\
\midrule
SpaceVLLM & 56.9 & 39.3 & 66.6 & 36.9 & 58.0 & 34.0 & 56.9 & 24.7 & 47.7 & 27.4 & 39.1 & 26.2 \\
STVG-o1 & \underline{60.3} & \underline{44.1} & \underline{73.3} & \underline{43.5} & 63.8 & 41.2 & \underline{68.5} & \underline{39.6} & 52.1 & 33.5 & 48.4 & 32.0 \\
Bridge-STG & -- & -- & -- & -- & \underline{64.1} & 41.5 & 67.5 & 38.6 & 52.6 & \underline{37.2} & \underline{52.4} & \underline{37.4} \\
ScanFocus & 55.5 & 41.8 & 67.5 & 42.2 & 62.4 & \underline{41.7} & 68.4 & 39.3 & \underline{53.3} & 36.5 & 50.6 & 36.0 \\
\midrule
\multicolumn{13}{@{}l}{\textit{Conventional Task-specific STVG upstreams}} \\
\addlinespace[1pt]
TA-STVG\textsuperscript{$\dagger$} & 52.89 & 38.97 & 62.67 & 36.72 & 60.71 & 40.43 & 66.50 & 37.05 & 50.89 & 33.34 & 46.79 & 33.06 \\
CG-STVG\textsuperscript{$\dagger$} & 52.76 & 38.41 & 61.38 & 36.21 & 60.32 & 39.80 & 65.30 & 36.40 & 50.64 & 33.19 & 46.51 & 32.21 \\
STCAT & 49.48 & 35.13 & 57.76 & 30.17 & -- & -- & -- & -- & 50.83 & 33.14 & 46.14 & 32.58 \\
\midrule
\textbf{TA\,$\times$\,CG\,(Ours)} & \scorewithgain{54.99}{+2.10} & \scorewithgain{40.53}{+1.56} & \textbf{65.69} & \textbf{38.10} & \scorewithgain{62.32}{+1.61} & \scorewithgain{41.45}{+1.02} & \textbf{68.45} & \textbf{38.70} & \scorewithgain{51.63}{+0.74} & \scorewithgain{33.85}{+0.51} & \textbf{46.94} & \textbf{33.12} \\
\addlinespace[2pt]
\textbf{TA\,$\times$\,STCAT\,(Ours)} & \scorewithgain{55.01}{+2.12} & \scorewithgain{40.43}{+1.47} & \textbf{65.78} & \textbf{38.53} & -- & -- & -- & -- & \scorewithgain{51.86}{+0.97} & \scorewithgain{34.11}{+0.77} & \textbf{47.57} & \textbf{33.58} \\
\addlinespace[2pt]
\textbf{CG\,$\times$\,STCAT\,(Ours)} & \scorewithgain{53.94}{+1.19} & \scorewithgain{39.30}{+0.89} & \textbf{63.28} & \textbf{36.90} & -- & -- & -- & -- & \scorewithgain{51.55}{+0.71} & \scorewithgain{33.87}{+0.68} & \textbf{47.20} & \textbf{32.86} \\
\midrule
\multicolumn{13}{@{}l}{\textit{Recent MLLM-based STVG upstreams}} \\
\addlinespace[1pt]
PTD\textsuperscript{$\ddagger$} & 56.78 & 44.01 & 73.02 & 44.83 & 62.19 & 43.11 & 70.35 & 42.05 & 52.07 & 35.69 & 50.82 & 34.06 \\
DeViL\textsuperscript{$\ddagger$} & 56.09 & 43.45 & 71.03 & 44.48 & 61.72 & 42.30 & 67.60 & 41.95 & 50.14 & 32.99 & 45.79 & 32.93 \\
\midrule
\textbf{PTD\,$\times$\,DeViL\,(Ours)} & \scorewithgain{57.56}{+0.78} & \scorewithgain{44.63}{+0.61} & \textbf{74.31} & \textbf{45.60} & \scorewithgain{64.50}{+2.31} & \scorewithgain{44.89}{+1.78} & \textbf{72.40} & \textbf{45.55} & \scorewithgain{53.16}{+1.09} & \scorewithgain{36.26}{+0.58} & \textbf{51.26} & \textbf{35.62} \\
\bottomrule
\end{tabular*}
\caption{Results on HC-STVG v1, HC-STVG v2, and VidSTG declarative subset. Values in parentheses indicate absolute improvements in m\_tIoU or m\_vIoU over the stronger input. Underlining marks the best score in each column among the leading methods listed for comparison~\cite{spacevllm,stvgo1,bridgestg,scanfocus}. $^{\dagger}$The VidSTG results  are obtained from our reproduction. $^{\ddagger}$Reproduced using the same evaluation protocol as TA-STVG. }
\label{tab:main_results}
\end{table*}

\section{Experiments}

\subsection{Experimental Setup}

\paragraph{Datasets.}
We evaluate VERDICT on the HC-STVG v1 test set, the HC-STVG v2 validation set~\cite{tang2021human}, and VidSTG declarative test queries~\cite{zhang2020where}. Due to space limitations, we report additional results on VidSTG interrogative queries in the supplementary material.

\paragraph{Evaluation Metrics.}
We follow prior work~\cite{tubedetr} and report m\_tIoU, m\_vIoU, vIoU@0.3, and vIoU@0.5. As in TA-STVG~\cite{tastvg}, we compute tIoU over frame indices and obtain vIoU by summing box IoUs over the temporal intersection and dividing by the number of frames in the temporal union.

\paragraph{Implementation Details.}
For query decomposition, sub-event segmentation, evidence generation, and R$^2$ Scoring, we use Qwen3-VL-8B-Instruct~\cite{bai2025qwen3vl} with greedy decoding. We aggregate two or three precomputed proposals and set the maximum initial clip length to $w=2$ seconds. We use the three core perspectives on both HC-STVG benchmarks and add a fourth, \textbf{Interaction}, on VidSTG because its queries often describe interactions between entities.

\subsection{Main Results}

We aggregate predictions from three task-specific STVG methods, STCAT~\cite{stcat}, CG-STVG~\cite{cgstvg}, and TA-STVG~\cite{tastvg}, and two more recent open-source MLLM-based methods, PTD~\cite{rasheed2026locate} and DeViL~\cite{gao2026detector}. We use official checkpoints and inference code without retraining and reevaluate PTD and DeViL under the protocol above. We omit STCAT on HC-STVG v2 because no official checkpoint is available.

Table~\ref{tab:main_results} shows that
(1) across all dataset--pair settings, VERDICT improves over the stronger input by 0.71--2.31 percentage points in m\_tIoU and 0.51--1.78 points in m\_vIoU. Although VERDICT focuses on temporal boundary refinement, its consistent m\_vIoU gains show that it also improves joint spatio-temporal grounding.
(2) A predictor with lower average temporal accuracy can still provide complementary boundary cues. On HC-STVG v1, STCAT trails TA-STVG in m\_tIoU (49.48\% versus 52.89\%), yet combining them yields 55.01\%.
(3) The gains extend to recent MLLM-based predictors. PTD $\times$ DeViL improves both metrics on all three benchmarks, with the largest gains on HC-STVG v2.

\subsection{Ablation Studies}

\begin{table}[t]
\centering
\small
\setlength{\tabcolsep}{4pt}
\begin{tabular}{@{}lcc@{}}
\toprule
& \multicolumn{2}{c}{m\_tIoU (\%)} \\
\cmidrule(lr){2-3}
Method & STCAT$\times$ TA  & STCAT$\times$ CG$\times$ TA \\
\midrule
Inputs & 49.48 / 52.89 & 49.48 / 52.76 / 52.89 \\
\midrule
\multicolumn{3}{@{}l}{\textit{Rule-based Aggregation}} \\
Union              & 50.99 & 49.92 \\
Temporal Consensus & --    & 54.26 \\
tIoU Voting        & --    & 53.81 \\
Temporal WBF       & --    & 54.01 \\
\midrule
\multicolumn{3}{@{}l}{\textit{Model-based Aggregation}} \\
Direct Scoring     & 52.94 & 53.81 \\
Vanilla Debate     & 51.93 & 52.56 \\
VERDICT w/o Debate & 53.64 & 54.17 \\
\midrule
VERDICT            & \textbf{55.01} & \textbf{55.63} \\
\bottomrule
\end{tabular}
\caption{Comparison with aggregation baselines.}
\label{tab:aggregation_baselines}
\end{table}

\paragraph{Comparison with Aggregation Baselines.}
We compare aggregation methods on HC-STVG v1 with two or three inputs. \emph{Union} spans the earliest endpoint to the latest. \emph{Temporal Consensus} selects the longest interval covered at each instant by at least two proposals. \emph{tIoU Voting} selects the proposal with the largest sum of tIoUs with the others. \emph{Temporal WBF} averages endpoints in the top-scoring cluster, weighting each proposal by its mean tIoU with the others. \emph{Direct Scoring} evaluates proposals independently and selects the highest-scoring one. In \emph{Vanilla Debate}, advocates defend proposals and a judge selects from the pooled endpoints. \emph{VERDICT w/o Debate} generates neutral observations with clips, perspectives, and verification fixed.

As shown in Table~\ref{tab:aggregation_baselines},
(1) VERDICT outperforms all applicable rule-based baselines in both settings, highlighting the value of checking disputed clips against the video.
(2) Direct Scoring and Vanilla Debate both underperform VERDICT, and Vanilla Debate falls below TA-STVG in both settings. Evaluating whole proposals may thus overlook local boundary errors.
(3) VERDICT outperforms \emph{VERDICT w/o Debate} by 1.37--1.46 m\_tIoU points, suggesting that opposing arguments elicit more useful evidence than neutral descriptions.
(4) Although CG-STVG alone underperforms TA-STVG, adding it to STCAT and TA-STVG raises m\_tIoU from 55.01\% to 55.63\%. Even a weaker predictor can thus contribute complementary boundary cues.

\begin{table}[t]
\centering
{
\small
\setlength{\tabcolsep}{4pt}
\begin{tabular}{cccc}
\toprule
CARD & MED & R$^2$ & m\_tIoU \\
\midrule
$\times$     & $\times$     & $\times$     & 51.93 \\
$\times$     & $\checkmark$ & $\checkmark$ & 54.27\tablefootnote{This variant processes the entire video and requires about five times as many MLLM calls as full VERDICT.} \\
$\checkmark$ & $\times$     & $\checkmark$ & 53.09 \\
$\checkmark$ & $\checkmark$ & $\times$     & 52.36 \\
\midrule
$\checkmark$ & $\checkmark$ & $\checkmark$ & \textbf{55.01} \\
\bottomrule
\end{tabular}
}
\caption{Ablation of method components.}
\label{tab:component_ablation}
\end{table}

\paragraph{Effectiveness of Each Component.}
We ablate each component on HC-STVG v1 using STCAT and TA-STVG. Table~\ref{tab:component_ablation} compares full VERDICT (row 5) with variants omitting one component (rows 2--4) or all three (Vanilla Debate, row 1).
(1) Removing CARD (row 2) lowers m\_tIoU by 0.74 points despite extending debate to the entire video. Focusing on disputed regions thus improves both accuracy and efficiency.
(2) Replacing MED with free-form arguments (row 3) lowers m\_tIoU by 1.92 points. Since both settings use three arguments per side, this gap suggests that complementary perspectives improve evidence quality.
(3) Replacing R$^2$ Scoring with a holistic judge (row 4) causes the largest drop (2.65 points), highlighting the value of separate reliability and relevance checks even when the evidence is structured.

\begin{table}[t]
\centering
{
\small
\setlength{\tabcolsep}{3pt}
\begin{tabular}{lc@{\hspace{10pt}}lc}
\toprule
\multicolumn{2}{c}{\textit{Evidence Perspective}} &
\multicolumn{2}{c}{\textit{R$^2$ Scoring}} \\
\cmidrule(lr){1-2}\cmidrule(lr){3-4}
Variant & m\_tIoU & Variant & m\_tIoU \\
\midrule
w/o Entity     & 54.27 & Reliability only & 52.76 \\
w/o Action     & 53.83 & Relevance only   & 54.15 \\
w/o Continuity & 53.40 &                  &       \\
\midrule
\multicolumn{4}{c}{Full VERDICT \quad \textbf{55.01}} \\
\bottomrule
\end{tabular}
}
\caption{Ablation of evidence perspectives and R$^2$ Scoring.}
\label{tab:evidence_ablation}
\end{table}

\paragraph{Effectiveness of Evidence Perspectives and R$^2$ Scoring.}
In the same setting, Table~\ref{tab:evidence_ablation} shows that
(1) removing any perspective lowers m\_tIoU, with the largest drop for \emph{w/o Continuity}. This suggests that even when the target or action is visible, neighboring context helps determine whether the event continues into the clip.
(2) Both \emph{Reliability only} and \emph{Relevance only} yield lower m\_tIoU than full VERDICT, highlighting the complementary roles of visual reliability and decision relevance in boundary refinement.

\begin{table}[t]
\centering
\begingroup
\small
\setlength{\tabcolsep}{1.7pt}
\begin{tabular}{@{}ccc@{\hspace{6pt}}ccc@{}}
\toprule
\multicolumn{3}{c}{Varying Accuracy ($\rho=0.70$)} & \multicolumn{3}{c}{Varying Agreement ($\alpha=0.70$)} \\
\cmidrule(lr){1-3}\cmidrule(lr){4-6}
$\alpha$ & Inputs & VERDICT & $\rho$ & Inputs & VERDICT \\
\midrule
0.60 & 50.98/51.59 & \textbf{54.70}\,(+3.11) & 0.50 & 51.85/51.53 & \textbf{56.94}\,(+5.09) \\
0.65 & 55.11/54.63 & \textbf{57.73}\,(+2.62) & 0.60 & 55.64/55.34 & \textbf{58.97}\,(+3.33) \\
0.70 & 59.46/59.04 & \textbf{62.21}\,(+2.75) & 0.70 & 59.46/59.04 & \textbf{62.21}\,(+2.75) \\
0.75 & 63.68/63.40 & \textbf{66.41}\,(+2.73) & 0.80 & 63.06/62.68 & \textbf{65.04}\,(+1.98) \\
0.80 & 67.70/67.96 & \textbf{70.95}\,(+2.99) & 0.90 & 66.42/66.36 & \textbf{67.33}\,(+0.91) \\
\bottomrule
\end{tabular}
\endgroup
\caption{Varying upstream accuracy or boundary agreement on HC-STVG v1. The Inputs columns report both m\_tIoU scores, and parentheses show gains over the stronger input.}
\label{tab:cross9}
\end{table}

\paragraph{Robustness to Upstream Accuracy and Complementarity.}
Since Table~\ref{tab:main_results} covers only methods with available checkpoints, we construct controlled prediction pairs on HC-STVG v1 to explore whether VERDICT generalizes to more advanced methods and diverse combinations. For sample $i\in\{1,\ldots,N\}$, let $G_i$ denote the ground-truth interval and $C_{j,i}$ the $j$th candidate interval, where $j\in\{1,2\}$. With $q_{j,i}=\operatorname{tIoU}(C_{j,i},G_i)$, we define
\[
\alpha=\frac{1}{N}\sum_i\max(q_{1,i},q_{2,i}),\quad
\rho=\frac{1}{N}\sum_i\operatorname{tIoU}(C_{1,i},C_{2,i}).
\]
Here, $\alpha$ averages the better of the two tIoU scores for each sample, while $\rho$ measures boundary agreement. Lower $\rho$ indicates greater potential complementarity. We vary $\alpha$ (0.60--0.80) or $\rho$ (0.50--0.90), fixing the other at 0.70. To rule out trivial geometric fusion, we require both the union and intersection of each pair to score below the better candidate.

As shown in Table~\ref{tab:cross9}, VERDICT outperforms the stronger input in every setting.
(1) As $\alpha$ increases, the gain remains between 2.62 and 3.11 points, suggesting that VERDICT retains its advantage with more accurate upstream inputs.
(2) As $\rho$ rises from 0.50 to 0.90, the gain falls from 5.09 to 0.91 points. VERDICT thus benefits more from complementary inputs but remains effective even at high agreement.

\section{Conclusion}
In this work, we investigate how to exploit complementary predictions from independently developed STVG methods. We propose VERDICT, a training-free aggregation framework that uses structured evidential debate to reconcile cross-method predictions. It replaces endpoint selection with local include-or-exclude decisions in disputed regions, grounds debate in multi-perspective visual evidence, and assesses its reliability and relevance separately before reconstructing boundaries. Experiments on three benchmarks and diverse upstream combinations show consistent improvements over the constituent predictors and representative aggregation baselines. Because VERDICT refines boundaries only within the proposal union, it cannot recover content missed by all inputs. Future work could extend verified reasoning beyond this union while preserving inference efficiency.

\section*{Acknowledgments}
This work was supported by the grants from the National Natural Science Foundation of China 62372014, Beijing Nova Program and Beijing Natural Science Foundation 4252040.

\bibliography{aaai2027}

\clearpage
\appendix
\section*{Supplementary Material}
We first supplement the main comparison with results on VidSTG interrogative queries, paired confidence intervals for gains over the stronger input, and a comparison of evaluation protocols. We then present additional ablations and qualitative examples, followed by a manually reviewed analysis of the remaining tIoU gap between VERDICT and the oracle. Finally, we discuss computational cost and other limitations before providing further experimental details and prompt templates.

\section{Additional Results for Main Comparison}
\label{sec:additional_main_results}

\subsection{Results on VidSTG Interrogative Subset}

The main paper reports results on the declarative subset of VidSTG. Here, we evaluate VERDICT on all 5,693 interrogative queries in the test set. We first use Qwen3-VL-8B-Instruct to answer each question from the video, then use the fixed answer to rewrite the question as a declarative sentence for VERDICT. As on the declarative subset, VERDICT improves over the stronger input on both m\_tIoU and m\_vIoU for all method pairs, as shown in Table~\ref{tab:vidstg_inter}.

\subsection{Confidence Intervals for Performance Gains}
\label{sec:gain_ci}

Table~\ref{tab:gain_ci} reports paired 95\% confidence intervals for the gains of VERDICT across the ten settings involving TA-STVG, CG-STVG, and STCAT. For each metric, we take the input with the higher mean score on the full evaluation split as the reference and keep it fixed across resamples.

We draw 5,000 bootstrap samples with replacement and compute the mean paired gain in each sample. The 2.5th and 97.5th percentiles of these gains give the confidence interval. On HC-STVG, we resample video--query pairs. On VidSTG, we apply the bootstrap separately to the 4,610 declarative and 5,693 interrogative queries. Within each split, we resample the 732 source videos, keeping all queries from each sampled video together, and average over queries. The intervals thus quantify sampling uncertainty with model predictions held fixed.

Across all ten settings, the 95\% confidence intervals lie entirely above zero for both m\_tIoU and m\_vIoU. These results support consistent gains over the stronger input in both temporal localization and joint spatio-temporal grounding on HC-STVG v1, HC-STVG v2, and both VidSTG query types.

\begin{table}[t]
\centering
\small
\newcommand{\intergain}[2]{\vtop{\offinterlineskip
  \halign{\hfil##\hfil\cr\textbf{#1}\cr
    \noalign{\kern0.9pt}(#2)\cr}}}
\setlength{\tabcolsep}{1.2pt}
\begin{tabular*}{\columnwidth}{@{\extracolsep{\fill}}lcccc@{}}
\toprule
Method & m\_tIoU & m\_vIoU & vIoU@0.3 & vIoU@0.5 \\
\midrule
TA-STVG & 49.51 & 28.72 & 40.26 & 27.30 \\
CG-STVG & 49.18 & 28.52 & 39.87 & 26.88 \\
STCAT   & 49.68 & 28.22 & 39.24 & 26.65 \\
\midrule
\textbf{TA\,$\times$\,CG\,(Ours)}
  & \intergain{50.08}{+0.57} & \intergain{29.05}{+0.33}
  & \textbf{40.40} & \textbf{27.42} \\
\addlinespace[2pt]
\textbf{TA\,$\times$\,STCAT\,(Ours)}
  & \intergain{50.42}{+0.74} & \intergain{29.30}{+0.58}
  & \textbf{40.91} & \textbf{27.86} \\
\addlinespace[2pt]
\textbf{CG\,$\times$\,STCAT\,(Ours)}
  & \intergain{50.24}{+0.57} & \intergain{29.19}{+0.66}
  & \textbf{40.86} & \textbf{27.45} \\
  \midrule
PTD   & 50.65 & 30.19 & 42.86 & 27.23 \\
DeViL & 48.28 & 28.30 & 37.99 & 27.33 \\
\midrule
\textbf{PTD\,$\times$\,DeViL\,(Ours)}
  & \intergain{51.26}{+0.61} & \intergain{30.56}{+0.37}
  & \textbf{43.07} & \textbf{27.82} \\
\bottomrule
\end{tabular*}
\caption{Results on VidSTG interrogative subset.
Parentheses give gains in m\_tIoU and m\_vIoU over the stronger
input for each metric, in percentage points.}
\label{tab:vidstg_inter}
\end{table}

\begin{table}[t]
\centering
\small
\setlength{\tabcolsep}{3pt}
\begin{tabular*}{\columnwidth}{@{\extracolsep{\fill}}lcc@{}}
\toprule
Input pair & $\Delta$ m\_tIoU & $\Delta$ m\_vIoU \\
\midrule
\multicolumn{3}{@{}l}{\textit{HC-STVG v1}} \\
TA $\times$ CG    & +2.10 [1.19, 3.05] & +1.56 [0.86, 2.30] \\
TA $\times$ STCAT & +2.12 [1.06, 3.17] & +1.47 [0.68, 2.24] \\
CG $\times$ STCAT & +1.19 [0.16, 2.25] & +0.89 [0.12, 1.67] \\
\midrule
\multicolumn{3}{@{}l}{\textit{HC-STVG v2}} \\
TA $\times$ CG    & +1.61 [1.03, 2.21] & +1.02 [0.61, 1.43] \\
\midrule
\multicolumn{3}{@{}l}{\textit{VidSTG (Decl.)}} \\
TA $\times$ CG    & +0.74 [0.35, 1.13] & +0.51 [0.09, 0.89] \\
TA $\times$ STCAT & +0.97 [0.55, 1.41] & +0.77 [0.49, 1.07] \\
CG $\times$ STCAT & +0.71 [0.26, 1.16] & +0.68 [0.41, 0.97] \\
\midrule
\multicolumn{3}{@{}l}{\textit{VidSTG (Inter.)}} \\
TA $\times$ CG    & +0.57 [0.17, 0.97] & +0.33 [0.08, 0.60] \\
TA $\times$ STCAT & +0.74 [0.35, 1.14] & +0.58 [0.29, 0.88] \\
CG $\times$ STCAT & +0.57 [0.16, 0.98] & +0.66 [0.44, 0.90] \\
\bottomrule
\end{tabular*}
\caption{Mean gains over the stronger input in percentage points.
Brackets give paired 95\% bootstrap confidence intervals.}
\label{tab:gain_ci}
\end{table}

\subsection{Evaluation Protocol}
\label{sec:evaluation_protocol}

Scores obtained under the native evaluation protocols of DeViL~\cite{gao2026detector} and PTD~\cite{rasheed2026locate} are unsuitable for direct comparison with prior frame-level STVG results. DeViL computes tIoU from timestamps in seconds and vIoU over sampled frames within the temporal union. The HC-STVG authors clarify that timestamps were marked manually and that the start and end frames were subsequently adjusted during box annotation when the target person was absent from some frames.\footnote{See the dataset authors' clarification at \url{https://github.com/tzhhhh123/HC-STVG/issues/9}.} Evaluating against the original timestamps therefore overlooks these boundary corrections.

PTD computes both metrics on sampled frame indices, which can penalize a more accurate boundary when the true boundary falls between samples. For example, one VidSTG query has a ground-truth start at frame 802, between sampled frames 797 and 817. Although frame 797 is closer to the true start, it lies outside the annotated interval, making frame 817 the first sampled frame counted as ground truth. Moving the predicted start from 817 to 797 reduces the start error from 15 frames to 5, yet lowers sampled-frame tIoU from 1.00 to 0.67.

We therefore reevaluate PTD and DeViL on the full annotation frame grid following TA-STVG~\cite{tastvg}, which accounts for the difference between their scores in our main results table and those reported in their original papers.

As shown in Table~\ref{tab:evaluation_protocol}, VERDICT improves on the stronger input in both metrics in eight of the nine settings. The exception is VidSTG (Decl.) under PTD scoring, where PTD leads DeViL by 4.54 points in m\_tIoU and 5.63 points in m\_vIoU, the largest input gap under this protocol. On these queries, sampled-frame scoring places VERDICT 0.57 and 0.63 points below PTD in m\_tIoU and m\_vIoU, respectively, while full-frame evaluation gives the same predictions gains of 1.09 and 0.58 points.

\begin{table}[t]
\centering
\small
\setlength{\tabcolsep}{2pt}
\begin{tabular*}{\columnwidth}{@{\extracolsep{\fill}}lccc@{}}
\toprule
Protocol & PTD & DeViL & VERDICT \\
\midrule
\multicolumn{4}{@{}l}{\textit{HC-STVG v1}} \\
TA-STVG & 56.78 / 44.01 & 56.09 / 43.45 & \textbf{57.56 / 44.63} \\
PTD     & 58.66 / 45.01 & 56.74 / 43.59 & \textbf{59.02 / 45.31} \\
DeViL   & 59.96 / 43.53 & 58.93 / 43.15 & \textbf{61.14 / 44.39} \\
\midrule
\multicolumn{4}{@{}l}{\textit{HC-STVG v2}} \\
TA-STVG & 62.19 / 43.11 & 61.72 / 42.30 & \textbf{64.50 / 44.89} \\
PTD     & 62.85 / 43.45 & 61.71 / 42.00 & \textbf{64.79 / 44.92} \\
DeViL   & 62.33 / 43.16 & 61.76 / 42.63 & \textbf{64.60 / 44.95} \\
\midrule
\multicolumn{4}{@{}l}{\textit{VidSTG (Decl.)}} \\
TA-STVG & 52.07 / 35.69 & 50.14 / 32.99 & \textbf{53.16 / 36.26} \\
PTD     & \textbf{54.29 / 38.61} & 49.76 / 32.98 & 53.72 / 37.98 \\
DeViL   & 52.07 / 36.09 & 50.18 / 33.55 & \textbf{53.17 / 36.70} \\
\bottomrule
\end{tabular*}
\caption{PTD, DeViL, and VERDICT evaluated by mapping the same
predictions to each protocol's frame grid. Each entry reports
m\_tIoU / m\_vIoU. Bold marks the best score for each metric
within a row.}
\label{tab:evaluation_protocol}
\end{table}

\section{Additional Ablation Studies}

We provide additional ablation studies to further examine several design choices of VERDICT. Unless otherwise specified, all experiments are conducted on HC-STVG v1 using the predictions of STCAT and TA-STVG. 

\subsection{Effect of Clip Length}

We study the effect of temporal decision granularity by varying the maximum disputed-clip length $w$ from 1.0 to 4.0 seconds while keeping all other settings fixed. As shown in Table~\ref{tab:clip_length}, increasing $w$ from 1.0 to 2.0 seconds reduces both the number of clips and the runtime per sample while improving m\_tIoU from 54.03 to 55.01. Very short clips can fragment the evidence needed for a boundary decision, whereas longer clips are more likely to straddle the true boundary and contain evidence for both inclusion and exclusion. We use 2.0 seconds as our default because it gives the highest m\_tIoU among the tested settings.

\begin{table}[t]
\centering
\small
\setlength{\tabcolsep}{4pt}
\begin{tabular}{cccc}
\toprule
$w$ (s) & m\_tIoU & Clips / sample & Time / sample (s) \\
\midrule
1.0 & 54.03          & 4.84 & 108.7 \\
1.5 & 54.65          & 3.62 &  92.5 \\
2.0 & \textbf{55.01} & 3.05 &  73.1 \\
2.5 & 54.35          & 2.71 &  68.6 \\
3.0 & 54.41          & 2.50 &  64.2 \\
4.0 & 54.10          & 2.19 &  55.2 \\
\bottomrule
\end{tabular}
\caption{Effect of the maximum disputed-clip length on HC-STVG v1
using TA-STVG and STCAT.}
\label{tab:clip_length}
\end{table}

\subsection{Effect of Frame Sampling}

With the maximum clip length fixed at 2.0 seconds, we vary the frame budgets for generation and verification one stage at a time. For evidence generation, we vary the number of frames sampled per disputed clip. For verification, we vary the number sampled per evidence item when scoring the visual reliability of Entity and Action evidence.

As shown in Table~\ref{tab:frame_sampling}, all five configurations outperform the stronger input, TA-STVG (52.89 m\_tIoU). With verification fixed at four frames, increasing generation from four to eight frames improves m\_tIoU from 54.68 to 55.01, with no further gain at 16 frames. With generation fixed at eight frames, increasing verification from two to four frames improves m\_tIoU by 0.88 points. Increasing verification to eight frames adds only 0.02 points while raising runtime per sample by 19.7\%, from 73.1 to 87.5 seconds. We therefore use eight frames for generation and four for verification by default.

\begin{table}[t]
\centering
\small
\setlength{\tabcolsep}{2pt}
\begin{tabular}{ccc}
\toprule
Generation / Verification frames & m\_tIoU & Time / sample (s) \\
\midrule
4 / 4           & 54.68          & 54.2 \\
8 / 4 \textbf{(default)} & \underline{55.01}          & 73.1 \\
16 / 4          & 54.96          & 99.4 \\
8 / 2           & 54.13          & 64.3 \\
8 / 8           & \textbf{55.03} & 87.5 \\
\bottomrule
\end{tabular}
\caption{Effect of frame sampling for evidence generation and
verification on HC-STVG v1 using TA-STVG and STCAT.}
\label{tab:frame_sampling}
\end{table}

\subsection{Effect of Spatial Cues}

We compare three settings for marking the referred subject. We omit the markers, use predicted subject boxes, or use ground-truth boxes as an oracle reference. As shown in Table~\ref{tab:spatial_cue}, adding predicted boxes improves m\_tIoU from 54.40 to 55.01, a gain of 0.61 points. Ground-truth boxes yield a further gain of only 0.08 points, suggesting that predicted boxes already provide most of the benefit of spatial prompting for temporal localization in this setting.

\begin{table}[t]
\centering
\small
\setlength{\tabcolsep}{6pt}
\begin{tabular}{lc}
\toprule
Spatial cue & m\_tIoU \\
\midrule
None                        & 54.40 \\
Predicted boxes             & 55.01 \\
Ground-truth boxes (oracle) & \textbf{55.09} \\
\bottomrule
\end{tabular}
\caption{Effect of spatial cues on HC-STVG v1 using TA-STVG and STCAT.}
\label{tab:spatial_cue}
\end{table}

\subsection{Effect of Query Decomposition}

We compare the full model with a variant that uses the original query $Q$ throughout. For clip-specific reasoning, VERDICT selects as $Q_c$ the sub-event whose localized span has the greatest temporal overlap with the disputed clip. If no sub-event overlaps the clip, it retains $Q$. As shown in Table~\ref{tab:query_decomposition}, using clip-specific queries improves m\_tIoU from 54.38 to 55.01, suggesting that the selected sub-event provides more focused guidance for local include-or-exclude decisions.

\begin{table}[t]
\centering
\small
\setlength{\tabcolsep}{6pt}
\begin{tabular}{lc}
\toprule
Query setting & m\_tIoU \\
\midrule
Original query $Q$        & 54.38 \\
Clip-specific query $Q_c$ & \textbf{55.01} \\
\bottomrule
\end{tabular}
\caption{Effect of query decomposition on HC-STVG v1 using TA-STVG
and STCAT.}
\label{tab:query_decomposition}
\end{table}

\section{Qualitative Results}

\begin{figure*}[p]
    \centering
    \includegraphics[width=\textwidth,height=0.90\textheight,keepaspectratio]{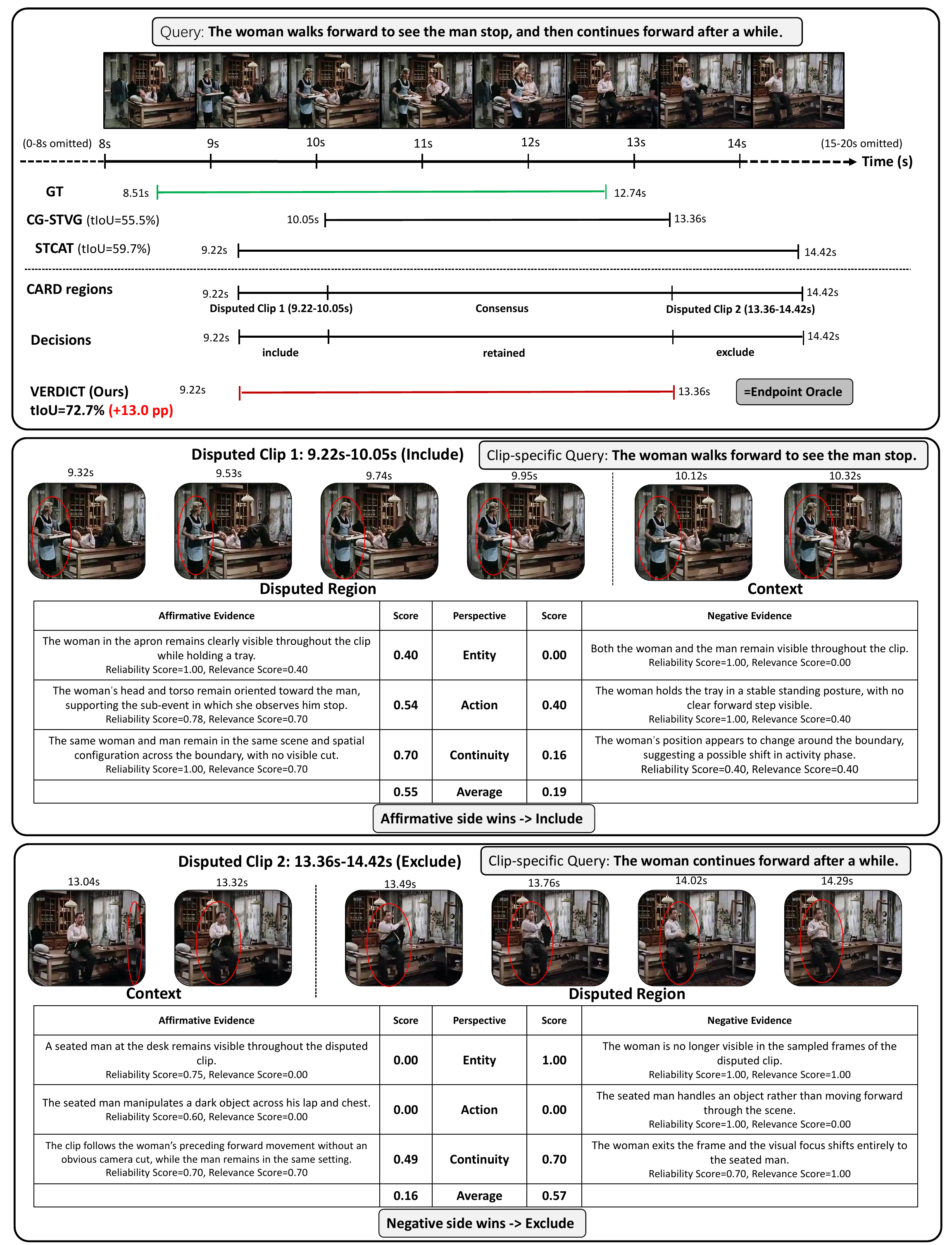}
    \caption{\textbf{Qualitative result on HC-STVG v1 using CG-STVG and STCAT.} VERDICT includes the left disputed clip but excludes the right one, thereby combining the earlier start boundary from STCAT with the earlier end boundary from CG-STVG. The reconstructed interval improves the strongest input by 13.0 tIoU points and matches the endpoint oracle. The evidence panels illustrate how entity, action, and continuity cues jointly support the two local boundary decisions.}
    \label{fig:vis1}
\end{figure*}

We present two qualitative examples that highlight complementary capabilities of VERDICT. In Fig.~\ref{fig:vis1}, the two upstream predictions exhibit opposite boundary errors: CG-STVG misses the early portion of the event, whereas STCAT substantially overextends its ending. For the left disputed clip, the target woman remains visible, oriented toward the man, and temporally continuous with the consensus region, leading to an include decision. For the right disputed clip, the woman has left the frame and the visual focus has shifted to the seated man, leading to exclusion. VERDICT therefore combines STCAT's start boundary with CG-STVG's end boundary and recovers the endpoint-oracle interval.

\begin{figure*}[p]
    \centering
    \includegraphics[width=\textwidth,height=0.90\textheight,keepaspectratio]{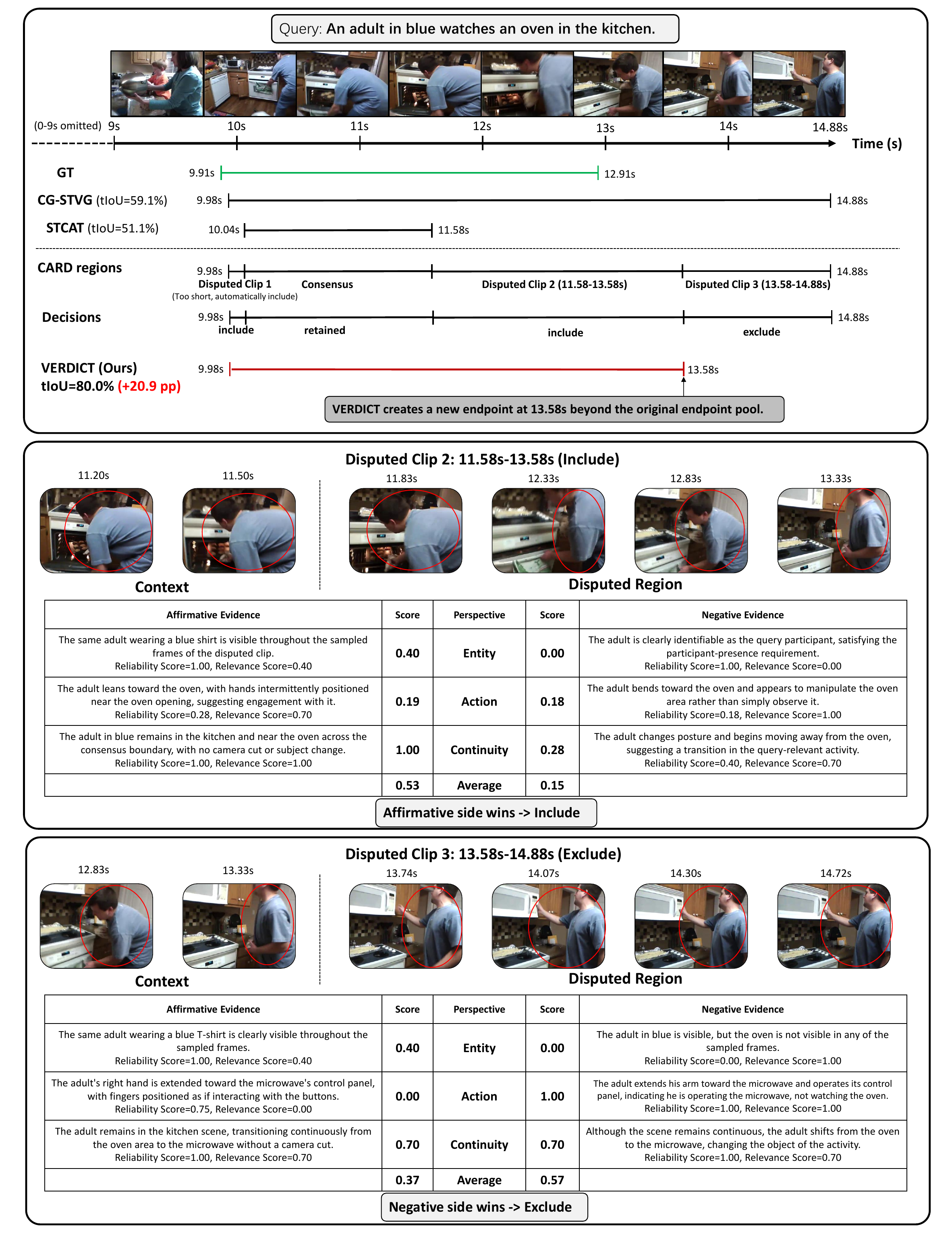}
    \caption{\textbf{Qualitative result on the VidSTG declarative split using CG-STVG and STCAT.} VERDICT retains the middle disputed clip, where the same subject and oven-related activity remain temporally continuous, but excludes the trailing clip after the activity shifts from the oven to the microwave. The resulting endpoint at 13.58\,s is absent from the original endpoint pool, improving the strongest input by 20.9 tIoU points and surpassing the endpoint oracle.}
    \label{fig:vis2}
\end{figure*}

Figure~\ref{fig:vis2} demonstrates a different form of boundary refinement. Although neither input provides the most appropriate ending, the local evidence distinguishes two adjacent disputed clips. The first is included because the same adult remains near the oven without a clear episode break, whereas the following clip is excluded because the observed action shifts to operating the microwave rather than watching the oven. These decisions produce a new boundary at 13.58\,s, beyond the original endpoint pool, allowing VERDICT to outperform even endpoint selection under oracle knowledge. Together, the examples show how R$^2$ Scoring suppresses unsupported or decision-irrelevant evidence and converts verified local include-or-exclude decisions into more accurate global boundaries.

\section{Error Analysis of the Oracle Gap}
\label{sec:oracle_gap_audit}

To understand what limits further gains in temporal grounding, we audited $N=100$ cases from the VidSTG declarative test subset using TA-STVG and STCAT as inputs. Gemini-3.1-Pro provided an initial error attribution for each case, and we manually reviewed every attribution. For case $i$, let $t_i^{\mathrm{oracle}}$ and $t_i^{\mathrm{VERDICT}}$ denote the tIoU scores of the Disputed-Aware Oracle and VERDICT against the same ground-truth interval. Let $g_{ik}$ denote the portion of this gap attributed to source $k$. Table~\ref{tab:oracle_gap_audit} reports the percentage of the total tIoU gap attributable to each source, summed across all audited cases:
\begin{equation}
S_k = 100 \times
\frac{\sum_{i=1}^{N} g_{ik}}
     {\sum_{i=1}^{N}
      \bigl(t_i^{\mathrm{oracle}} - t_i^{\mathrm{VERDICT}}\bigr)}.
\label{eq:oracle_gap_share}
\end{equation}

\begin{table}[t]
\centering
\small
\setlength{\tabcolsep}{6pt}
\begin{tabular}{@{}lr@{}}
\toprule
Source                         & Share of total gap (\%) \\
\midrule
\textbf{Annotation ambiguity}  & \textbf{14.5} \\
\addlinespace[2pt]
\textbf{Model capability}      & \textbf{65.5} \\
\quad Judge scoring errors     & 44.0 \\
\quad Insufficient evidence    & 21.5 \\
\addlinespace[2pt]
\textbf{Method limitations}    & \textbf{20.0} \\
\quad Clip granularity         & 15.8 \\
\quad Other design limitations &  4.2 \\
\bottomrule
\end{tabular}
\caption{Attribution of the remaining tIoU gap across 100 manually
reviewed cases. All entries use the total gap in
Eq.~\ref{eq:oracle_gap_share} as their denominator.}
\label{tab:oracle_gap_audit}
\end{table}

\paragraph{Annotation Ambiguity.}
Annotation ambiguity accounts for 14.5\% of the total gap. Some events have more than one plausible start or end point, while some queries describe multiple occurrences of the same event. In either case, a prediction can be consistent with both the video and the query yet receive a lower tIoU because it differs from the annotated interval.

\paragraph{Model Capability.}
Limitations of the underlying MLLM account for 65.5\% of the total gap. Judge scoring errors alone account for 44.0\%. In these cases, the generated evidence already supports the correct clip decision, and correcting its scores is sufficient to recover that decision. A further 21.5\% stems from insufficient evidence generated for the correct side. A separate experiment on HC-STVG v1 with TA-STVG and STCAT as inputs shows how a stronger model can benefit the same debate framework. Replacing Qwen3-VL-8B-Instruct with Gemini-3.8-Flash for evidence generation and scoring raises m\_tIoU from 55.01 to 56.96, a gain of 1.95 points.

\paragraph{Method Limitations.}
The remaining 20.0\% of the gap reflects limitations of VERDICT itself. The two-second clip granularity accounts for 15.8\% of the total gap. Even correct decisions on all disputed clips can leave a boundary error when the oracle boundary falls within a clip. Other design choices, including the evidence perspectives and the interval-merging rule, account for the remaining 4.2\%. The larger contribution from clip granularity suggests retaining clip-level verification while refining the start and end points within the boundary clips.

\section{Limitations}

\paragraph{Computational Cost.}
Table~\ref{tab:efficiency} compares the average time required by VERDICT and Vanilla Debate to aggregate existing upstream predictions on HC-STVG v1. VERDICT takes $1.55\times$ as long as Vanilla Debate with two inputs and $1.21\times$ as long with three.

Table~\ref{tab:cost_per_video} provides a per-video breakdown for VERDICT with TA-STVG and STCAT as inputs. In this setting, VERDICT processes 3.05 disputed clips per video on average. The full pipeline averages 37.92 MLLM calls and 95.56k tokens per video. Evidence-generation and scoring requests can be batched across clips, bringing the measured aggregation time to 73.14 seconds per video. This latency makes the current implementation better suited to offline aggregation.

\begin{table}[t]
\centering
\small
\setlength{\tabcolsep}{6pt}
\begin{tabular}{lcc}
\toprule
Method & $K=2$ & $K=3$ \\
\midrule
Vanilla Debate & 47.2 & 70.8 \\
VERDICT        & 73.1 & 85.7 \\
\bottomrule
\end{tabular}
\caption{Average aggregation time per sample (seconds) on HC-STVG v1,
excluding upstream prediction generation. The two-input setting ($K=2$)
uses TA-STVG and STCAT. The three-input setting ($K=3$) also includes
CG-STVG.}
\label{tab:efficiency}
\end{table}

\begin{table}[t]
\centering
\small
\setlength{\tabcolsep}{6pt}
\begin{tabular}{lr}
\toprule
Metric & Average per video \\
\midrule
Disputed clips       & 3.05   \\
MLLM calls           & 37.92  \\
Tokens               & 95.56k \\
Aggregation time (s) & 73.14  \\
\bottomrule
\end{tabular}
\caption{Per-video inference cost of VERDICT on HC-STVG v1 with
TA-STVG and STCAT as inputs.}
\label{tab:cost_per_video}
\end{table}

\paragraph{Scope of Refinement.}
VERDICT depends on the coverage and spatial predictions of its upstream methods. It restricts temporal refinement to the union of the input proposals and therefore cannot recover target content missed by all upstream methods. Moreover, the current framework refines only temporal boundaries while retaining a selected upstream spatial trajectory, so errors in the spatial boxes may remain in the final tube. Future work may extend verified reasoning beyond proposal-supported regions and jointly refine temporal boundaries and spatial trajectories.

\section{Additional Experimental Details}

\paragraph{Datasets.}
HC-STVG v1 contains 5,660 human-centric video--query pairs from multi-person scenes, split into 4,500 training and 1,160 test pairs. HC-STVG v2~\cite{tang2021human} contains 10,131 training, 2,000 validation, and 4,413 test samples. Since its test annotations are unavailable, we follow prior work~\cite{tubedetr,tastvg} and evaluate on the validation set. VidSTG~\cite{zhang2020where} contains 99,943 video--query pairs, with 80,684 for training, 8,956 for validation, and 10,303 for testing. We report results for all 4,610 declarative test queries in the main paper and all 5,693 interrogative test queries in Table~\ref{tab:vidstg_inter}. HC-STVG v1 and v2 assess human-centric grounding at different scales, while VidSTG provides a complementary evaluation on more diverse videos and referring expressions.

\paragraph{Evaluation Metrics.}
Following prior work~\cite{tubedetr,stcat,tastvg}, we evaluate on the original frame grid. Let $C$ and $G$ denote the sets of frame indices in the predicted and ground-truth intervals, respectively, and let $\operatorname{IoU}_t$ denote the spatial IoU between their bounding boxes at frame $t$. The sample-level metrics are
\[
\operatorname{tIoU} = \frac{|C \cap G|}{|C \cup G|},
\qquad
\operatorname{vIoU} =
\frac{\sum_{t \in C \cap G} \operatorname{IoU}_t}{|C \cup G|}.
\]
Averaging these scores over all evaluation samples gives m\_tIoU and m\_vIoU. We also report vIoU@$R$, the percentage of samples with $\operatorname{vIoU} > R$, for $R \in \{0.3, 0.5\}$.

\paragraph{Additional Implementation Details.}
To generate the upstream predictions on VidSTG, we use 48 frames for CG-STVG and TA-STVG, compared with 64 in their original evaluations. Our reference implementation runs Qwen3-VL-8B-Instruct in BF16 on a single NVIDIA GeForce RTX~4090 GPU with 24\,GB of memory. We batch up to 32 evidence-generation or scoring requests at a time with vLLM.

To avoid fragmented decision units, we merge disputed clips of at most 0.2 seconds with adjacent disputed clips when possible. We include any remaining isolated short clips without debate, assigning $a_c=1/|\mathcal{D}|$ and $n_c=0$. We uniformly sample 16 frames per proposal for sub-event segmentation. For each disputed clip $c$, we use the sub-event spans localized within the shortest proposal covering its midpoint. For Entity and Action, we sample 8 frames per disputed clip for evidence generation and 4 per evidence item for reliability scoring. Continuity uses the original query $Q$ for both generation and scoring, incorporating up to 2 seconds of neighboring consensus context when available and local context otherwise.

After merging, let $\mathcal{P}$ denote the resulting disputed clips and $t_c$ the midpoint of clip $c$. We measure the evidence supporting a candidate interval $C$ by summing the evidence margins of the clips whose midpoints fall within it:
\[
M(C)=\sum_{\substack{c\in\mathcal{P}\\ t_c\in C}}(a_c-n_c).
\]
We compare the consensus-based reconstruction and the original proposals using $M(C)$. If no consensus exists, we compare the original proposals directly. If there are no disputed clips, we instead average the proposal starts and ends separately to obtain the initial interval.

With two inputs, we return the interval selected in this step. With three inputs, we add its start and end to the set of proposal and clip endpoints. We consider all intervals formed by pairs of distinct endpoints and select the one with the highest combined support from proposal coverage and clip evidence.

\section{Prompts}
\label{sec:verdict_prompts}
We give the prompt templates in inference order. Angle brackets denote sample-specific inputs. Where the two sides share instructions, we print them once and mark the role-specific instructions separately.

\begingroup
\lstset{basicstyle=\ttfamily\scriptsize,
  columns=fullflexible,keepspaces=true,showstringspaces=false,
  breaklines=true,breakatwhitespace=false,frame=single,framerule=0.3pt,
  xleftmargin=2pt,xrightmargin=2pt,
  aboveskip=4pt,belowskip=4pt}

\subsection{Query Decomposition and Sub-Event Localization}

For VidSTG interrogative queries, we first ask the model to answer the question using the video. A second, text-only call rewrites the question using that fixed answer. The resulting statement becomes the input query for grounding. Declarative queries enter the grounding pipeline directly.

\promptheading{Video question answering (interrogative queries only).}

\begin{lstlisting}
Answer the question from ONLY the supplied video. You MUST provide the single most plausible answer; never abstain or leave the answer blank. Then express the same event as one short, grammatical declarative sentence.
CRITICAL: Preserve semantic roles and direction. Before writing, identify (1) who/what performs the action or is the relation's source, (2) the exact action/relation, and (3) who/what receives the action or is the relation's other endpoint. Determine which slot the WHO/WHAT question asks for, and insert the answer in that exact slot. Do not reverse the actor and receiver.
Prefer the simplest active sentence that states the event. The answer does NOT need to be the grammatical subject when it is the receiver/object. Use passive voice only if it preserves the exact same event and roles. For spatial relations, keep the same relation and its direction. Keep body-part relations (e.g. holds someone's hand) exact. Do not add actions, participants, or objects.
Examples:
Q: "Who touches the horse?" Answer: "the child." Correct: "The child touches the horse." Incorrect: "The child is touched by the horse."
Q: "What hugs the adult?" Answer: "a cat." Correct: "A cat hugs the adult." Incorrect: "A cat is hugged by the adult."
Q: "What does the adult ride?" Answer: "a boat." Correct: "The adult rides a boat." Incorrect: "A boat rides the adult."
Q: "Who does the adult speak to?" Answer: "the woman in red." Correct: "The adult speaks to the woman in red." Incorrect: "The woman in red speaks to the adult."
Final check: read the declarative literally and convert it back to "actor performs action/relation to receiver/target". It must match the question with the answer inserted. If it does not, rewrite it. Use only minimal visible descriptors; when unsure, still answer and note uncertainty separately.
Return JSON only: {"answerable": true, "answer_phrase": "...", "actor": "...", "action_relation": "...", "other_entity": "...", "answer_role": "actor/subject or receiver/object or relation endpoint", "declarative_sentence": "...", "evidence_frames": [1-based frame numbers], "uncertainty_note": "..."}.
Question: <QUESTION>
The supplied video spans the complete original timeline and is sampled with timestamps. No answer, box, GT interval or reference sentence is provided.
\end{lstlisting}

\promptheading{Additional instruction if the answer is missing.}

\begin{lstlisting}
MANDATORY ANSWER: Even if the evidence is uncertain, return your single best visible candidate in answer_phrase. Never return an empty answer. For who, name a person or an animal, not the ridden object. Record uncertainty separately.
\end{lstlisting}

\promptheading{Declarative rewriting with the fixed answer.}

\begin{lstlisting}
Rewrite the question as a grammatical DECLARATIVE sentence using the FIXED answer. Do not answer the question again. Do not judge visual truth: no video is provided.
First derive a declarative question_template containing exactly one [ANSWER] slot. Then fill the slot with the fixed answer, preserving its words except terminal punctuation and sentence-initial capitalization.
Preserve meaning, NOT question word order. Rearranging question syntax is REQUIRED:
- Subject question: "Who opens the gate outside?" -> "[ANSWER] opens the gate outside."
- Object question: "What does the mechanic fix in the garage?" -> "The mechanic fixes [ANSWER] in the garage." REMOVE does, inflect the original verb, and MOVE the missing object AFTER the verb. Never write "[ANSWER] does the mechanic fix ...?"
- Preposition object: "Who is the cart away from outdoors?" -> "The cart is away from [ANSWER] outdoors."
- Spatial subject: "What is below the green shelf in the garage?" -> "[ANSWER] is below the green shelf in the garage."
Retain all known entities, descriptors, the original action/spatial relation, and every place/time phrase. Never swap the two endpoints, replace a spatial predicate with an action, or omit a modifier. If the original is malformed, minimally restore a missing grammatical function word only when justified; briefly mark genuine ambiguity. Do not rewrite an object question as an identity statement.
Both template and completed sentence must be STATEMENTS ending with a period, not a question mark. Check subject, finite verb, and object/preposition slot before returning. The fixed answer may be factually wrong; do not change its words to repair that. uncertainty_note must be empty unless there is a source-syntax ambiguity; then at most 16 words. Never claim visual evidence or call a consistent answer inconsistent.
PARTICIPANT RETENTION CHECK: Compare the template to the question. EVERY fully specified participant noun phrase in the question must still occur verbatim in the template. The unknown is an additional slot, never a replacement for a known participant. If any known participant disappeared, reconstruct the template again. A malformed source is not permission to delete an entity.
MINIMAL GRAMMAR RESTORATION: Retain both endpoints of a binary relation. The relational adjective "away" connects one entity to another via "away from". If the source omits that required function word, restore only the missing "from", keep the already-specified entity as the relation source when the question names it before "away", put [ANSWER] after "from", and retain the trailing location. Briefly note the missing source preposition; do not collapse the relation into an identity or one-participant statement.
Return JSON only: {"question_template":"... [ANSWER] ...", "answer_phrase":"...", "declarative_sentence":"...", "uncertainty_note":""}.
Question: <QUESTION>
Fixed answer: <FIXED_ANSWER>
\end{lstlisting}

\paragraph{Query decomposition.}
We first decompose a potentially compositional query into an ordered sequence of atomic sub-events.

\begin{lstlisting}
You decompose a video grounding query into an ordered list of atomic sub-events (action chain).
Query: <ORIGINAL_QUERY>
Rules:
- Each sub-event must be a self-contained short phrase describing ONE visual action or state change.
- Preserve temporal order (earlier actions first).
- Split on commas, "then", "and then", "after", semicolons, or clear sequential clauses when they denote distinct actions.
- Do NOT split fixed phrases that describe one continuous action episode (e.g. "takes her arm and walks").
- If the query describes only one action episode, return a list of length 1.
- Do not add events not implied by the query.
Subject / referent rules:
- EVERY sub-event MUST start with an explicit subject noun phrase.
- NEVER start with He, She, They, It.
- Avoid bare him/her/them when the referent could be ambiguous; rewrite with full noun phrases from the query.
- Keep each person's full phrase consistent across sub-events when roles could collide.
Return ONLY valid JSON:
{
  "sub_events": [
    "sub-event 1 in English with explicit subject",
    "sub-event 2 in English with explicit subject"
  ]
}
\end{lstlisting}

\paragraph{Sub-event localization.}
Given the resulting sub-event sequence, we temporally localize each sub-event within each upstream proposal using 16 uniformly sampled frames. The localization template mentions red ellipses, but this call supplies unmarked frames and leaves the full-query field empty.

\begin{lstlisting}
You are analyzing a video clip to determine the exact timing boundaries of each sub-event in an action chain.
Task: Divide the entire time segment [<AGENT_SPAN_START>s, <AGENT_SPAN_END>s] into continuous, non-overlapping sub-segments. Each sub-segment must correspond to exactly one sub-event from the provided list.
Input:
- Video frames: <FRAMES_PER_SEGMENT> sampled frames from [<AGENT_SPAN_START>s, <AGENT_SPAN_END>s]
- All frames have red ellipse annotations marking the subject
Full Query: ""
Sub-events (in chronological order):
0. "<SUB_EVENT_0>"
1. "<SUB_EVENT_1>"
2. "<SUB_EVENT_2>"
Requirements:
1. COMPLETE COVERAGE: first starts at <AGENT_SPAN_START>s; last ends at <AGENT_SPAN_END>s.
2. NO GAPS: if sub-event i ends at T, sub-event i+1 starts at exactly T.
3. ORDER PRESERVING: same order as the list.
4. BOUNDARY DETECTION: use visual cues of action transitions (motion direction, pose change, object state change).
5. SINGLE ASSIGNMENT: one time segment per sub-event; adjacent sub-events may share the boundary timestamp.
6. If two sub-events are simultaneous or visually indistinguishable, assign consecutive ranges (e.g. 5.0-6.5 and then 6.5-8.0).
Return ONLY valid JSON:
{
  "segmentation": [
    {"sub_event_index": 0, "start": <AGENT_SPAN_START>, "end": <BOUNDARY_1>},
    {"sub_event_index": 1, "start": <BOUNDARY_1>, "end": <BOUNDARY_2>},
    {"sub_event_index": 2, "start": <BOUNDARY_2>, "end": <AGENT_SPAN_END>}
  ]
}
\end{lstlisting}

\subsection{Multi-Perspective Evidence Generation}

For each disputed clip, the affirmative side argues for inclusion and the negative side for exclusion. The clip prompt generates Entity, Interaction, Action, and a local Continuity item in that order. We discard the local Continuity item and generate Continuity separately using the original query and neighboring context. The three-perspective setting scores Entity, Action, and this context-based Continuity item. The four-perspective setting also scores the saved Interaction item. For clarity, Fig.~3 of the main paper numbers the evidence on each side according to the three core perspectives (Entity, Action, and Continuity), independently of the evidence IDs used in the prompts below.

\promptheading{Clip evidence for both sides.}
\begin{lstlisting}
You are the [Affirmative | Negative] side in a structured debate for temporal grounding.
Query: <DEBATE_QUERY>
Disputed clip:
[<CLIP_START>, <CLIP_END>] seconds
Task:
Argue that [Aff: the clip SHOULD be included as part of the event described by the query
          | Neg: the disputed clip SHOULD NOT be included because it does not support the event].
Important rules:
- Do NOT output sub-time-spans; NEVER write "throughout the clip" / "the whole clip" / "from Xs to Ys".
- Use only visual facts from the sampled frames; do not invent motion from a single static pose.
- Each evidence item is atomic: one visual fact, one dimension; do NOT reuse the same observation across dimensions.
- Do NOT write conclusions like "this clip is not part of the event" as visual facts. Write the concrete visible cue.
- If a dimension cannot be judged, say weak/unclear for that dimension; do not invent evidence.
- Reasoning may connect visual_fact to the stance, but must not introduce new visual facts.
[Aff]
You argue for INCLUDE.
Do NOT borrow evidence from another dimension just to strengthen INCLUDE.
Do NOT use subject absence, event-not-started, or event-ended as positive evidence.
For compound queries, the clip may support one necessary stage; do not claim missing stages are visible unless observed.
[Neg]
You argue for EXCLUDE.
Negative evidence must identify a concrete boundary reason: wrong/missing essential participant, clearly different/opposite action, before-event, after-event, broken continuity, or a new episode.
Do NOT make exclusion strong merely because one sub-action of a compound query is absent from this clip.
Do NOT repeat the same missing cue across multiple dimensions.
Return exactly four items in this order.
1. participant_presence (A1|N1): Check whether the required participants are visible and identifiable. Do not discuss action or continuity.
2. interaction_or_spatial_relation (A2|N2): Check relative position, distance, orientation, or contact with the intended target. Distinguish an observed relation from a plausible but unobserved one.
3. action_observation (A3|N3): Check concrete body or object cues for the action. Walking stance, arm swing, or a reaching arm can be diagnostic. Generic non-visibility or identity alone is not action evidence.
4. temporal_continuity (A4|N4): Check whether the subject's change in position or activity across frames fits the query, e.g. approaching versus moving away, or maintaining versus breaking contact. Do not infer motion from one frame.
Return ONLY valid JSON:
{"side":"affirmative|negative","claim":"include|exclude",
 "evidence":[
  {"id":"A1|N1","dimension":"participant_presence","visual_fact":"...","reasoning":"..."},
  {"id":"A2|N2","dimension":"interaction_or_spatial_relation","visual_fact":"...","reasoning":"..."},
  {"id":"A3|N3","dimension":"action_observation","visual_fact":"...","reasoning":"..."},
  {"id":"A4|N4","dimension":"temporal_continuity","visual_fact":"...","reasoning":"..."}]}
\end{lstlisting}

\promptheading{Continuity evidence.}

Evidence IDs are local to each generation prompt. This prompt returns one item per side, so its output numbering starts at one again.

\begin{lstlisting}
You are the [Affirmative | Negative] side. Produce exactly ONE temporal_continuity evidence item.
Query (tie evidence to this subject and activity phase): <ORIGINAL_QUERY>
Disputed clip: [<CLIP_START>, <CLIP_END>] s
Consensus region: [<CONSENSUS_START>, <CONSENSUS_END>] s
  # or: none (candidate spans do not overlap)
Images cover [<EVIDENCE_WINDOW_START>, <EVIDENCE_WINDOW_END>] s (consensus -> disputed).
Yellow * (bottom-right) = inside disputed clip; unmarked = context only.
[Aff]
Task (COARSE): the disputed clip continues the consensus segment -- no obvious episode switch.
- Same query subject/scene continues; no clear reset/hard break at the boundary.
- Do NOT claim subject/action absence.
[Neg]
Task (SPECIFIC): the disputed clip does NOT continue the consensus segment.
- Option A -- camera cut: obvious shot change / hard edit / angle jump (describe what changes).
- Option B -- query-subject break: observable discontinuity on the query subject(s).
If not a camera-cut claim, it must concern query subject(s), not bystander/group motion alone.
Avoid micro head/gaze changes only; do not import query verbs not visible in the frames.
Definition:
- CONTINUOUS = one uninterrupted query-relevant episode across consensus and disputed clip.
- NOT CONTINUOUS = an obvious episode boundary FOR THE QUERY EVENT.
- Query-relevant = query main subject(s) and activity phase, not bystanders or generic scene motion.
- This is not fine-grained pose scoring; micro head/gaze/expression alone is not an episode boundary.
FORBIDDEN:
- Do NOT argue from subject absence / invisible subject / "action not happening".
- Judge ONLY whether the same query-relevant episode continues into the disputed clip.
Return ONLY valid JSON:
{
  "side": "affirmative|negative",
  "claim": "include|exclude",
  "evidence": [{
    "id": "A1|N1",
    "dimension": "temporal_continuity",
    "visual_fact": "[Aff: same subject/scene continues, no obvious switch | Neg: camera cut OR query-subject discontinuity]",
    "reasoning": "[Aff: why INCLUDE | Neg: why EXCLUDE]"
  }]
}
\end{lstlisting}

\subsection{Reliability and Relevance Scoring}

R$^2$ Scoring evaluates each evidence item along two dimensions. Reliability measures whether the evidence is visually supported, whereas Relevance measures whether the evidence logically supports the corresponding include-or-exclude position. For Entity, Interaction, and Action, we verify individual frames and average the frame scores, while Continuity reliability is evaluated using the complete context window. We multiply each item's Reliability and Relevance scores.

\subsubsection{Reliability Scoring}\leavevmode\par

\promptheading{Frame-based reliability.}

\begin{lstlisting}
You are a strict image-text verifier for temporal grounding evidence.
You will see ONE annotated frame from a disputed clip.
Verify only whether this frame supports the evidence's VISUAL FACT.
Do NOT decide include/exclude or which side should win.
Query context (for identifying subject/object only): <DEBATE_QUERY>
Evidence side: affirmative|negative
Evidence dimension: participant_presence|interaction_or_spatial_relation|action_observation
Evidence visual fact to verify: <visual_fact>
Hard verification rules:
- Verify only concrete visible content in this image and its annotations.
- Do not infer action/intention/sequence from the query wording alone.
- Keep dimensions decoupled (absence != action; action != continuity).
- Wrong dimension or not checkable in this frame -> confidence <= 0.4.
- If visual_fact mixes dimensions, verify only the assigned dimension; cap at 0.4 unless that part alone is clear.
- Ignore the side's reasoning if it adds visible claims not present in visual_fact.
- For missing-action facts, distinguish "not visible in this frame" from "visually contradicted".
- participant_presence (A1/N1): are required people/objects visible and identifiable?
- interaction_or_spatial_relation (A2/N2): check visible position, orientation, distance, or contact with the target.
- action_observation (A3/N3): assess concrete body/object cues; a static pose supports an action only when diagnostic.
Annotations: red ellipse marks the query subject when available.
Scoring:
1.0 clear support
0.7 minor ambiguity
0.4 weak / partial / dimension mismatch
0.0 no support / contradiction / not checkable
Return ONLY valid JSON:
{"confidence": 0.0, "reason": "brief reason based only on this image and its annotations"}
\end{lstlisting}

\promptheading{Continuity reliability.}

\begin{lstlisting}
You are a temporal-continuity video judge. Score how well the VIDEO supports the evidence REASONING.
Video (~<EVIDENCE_WINDOW_DURATION>s, [<EVIDENCE_WINDOW_START>, <EVIDENCE_WINDOW_END>] s):
- Red ellipse = query subject (when bbox exists).
- Disputed [<CLIP_START>, <CLIP_END>] s: cyan border, "DISPUTED", and a yellow * on each frame.
- Other frames = consensus-side context. Consensus: [<CONSENSUS_START>, <CONSENSUS_END>].
Query (context only): <ORIGINAL_QUERY>
Side: affirmative|negative
Visual fact: <visual_fact>
Reasoning: <reasoning>
[Aff]
- Match the video to what the reasoning claims at the consensus-to-disputed boundary.
- The same people appearing in the frames does not automatically support the evidence if the reasoning claims a specific continuing phase.
Calibration:
1.0 seamless query-subject continuation
0.7 mostly matches
0.4 weak/generic
0.0 video shows a cut/reset while the reasoning claims continuation
[Neg]
- If the reasoning claims a cut, determine whether a clear cut is visible.
- Otherwise, determine whether the video shows the claimed query-subject phase break.
- If the reasoning contradicts the video (e.g. claims absence while the subject is visible), assign 0.0.
Calibration:
1.0 hard cut or clear subject break
0.7 mostly matches
0.4 weak/vague
0.0 contradicts the video
The reason must state what is observed in the video and how it compares with the reasoning.
confidence must be one of {1.0, 0.7, 0.4, 0.0}.
Return ONLY valid JSON:
{"confidence": 0.7, "reason": "1-2 sentences: video vs reasoning"}
\end{lstlisting}

\subsubsection{Relevance Scoring}\leavevmode\par

\promptheading{Entity relevance.}

\begin{lstlisting}
You are a strict text-only logical judge for temporal grounding.
Assume the visual fact is TRUE. Score how strongly it supports the side's claim for the DISPUTED CLIP.
Do NOT re-verify the video. Score only slot [A1 | N1] (participant_presence).
Query: <DEBATE_QUERY>
Side's claim:
[Aff/A1: include the disputed clip as part of the query event
| Neg/N1: exclude the disputed clip from the query event]
Evidence slot: A1|N1
Evidence dimension: participant_presence
Visual fact: <visual_fact>
Side's reasoning: <reasoning>
Core principles:
- Score ONLY participant visibility/identity. Do not score action or continuity here.
- Penalize circular evidence that only restates "this is [not] part of the event".
- Ignore reasoning that adds facts not contained in the visual fact.
- For the negative side, absence or non-visibility of a query-required participant is scored, not failure to observe an action.
Participant definition:
- Participants are agents named in the query (e.g. "the man in blue").
- Props, furniture, clothing items, manipulated objects, and sub-actions are NOT participants unless named as actors.
- If multiple participants are named, evaluate each.
[Aff/A1]
- Presence is usually necessary but weak for inclusion and should typically receive 0.4.
- If a required participant is absent, assign 0.0 because this contradicts inclusion.
- 1.0 decisive presence (rare)
- 0.7 strong
- 0.4 typical necessary-condition evidence
- 0.0 irrelevant, circular, or supportive of exclusion
- Wrong-dimension evidence receives at most 0.4.
[Neg/N1]
- "not visible", "no visible [person]", and "not clearly visible [person]" indicate ABSENCE.
- Identity hedges such as "not clearly identifiable as the target" do NOT indicate absence.
- Apply the following checklist IN ORDER and STOP at the first match:
  (1) Explicit absence phrases ("not visible", "no visible [named]", "not visible in any/all frames", or "no clearly visible [named]") -> 0.7-1.0.
      This applies even if another named participant is affirmed present.
      Identity hedges, empty furniture, missing props, and phrases such as "no one sitting on the chair" do not satisfy this condition.
  (2) If ANY query-named participant is present, visible, or identifiable -> MUST be 0.0.
      Any pose counts as presence; pose belongs to action_observation / A3.
  (3) If a named participant is present but the fact only denies a prop, furniture item, or unnamed auxiliary -> MUST be 0.0.
  (4) If a named participant is present and the fact only contains an identity hedge about a DIFFERENT named person -> MUST be 0.0.
  (5) Otherwise, vague, hedged, or partial-frame evidence receives 0.4.
- Never use "necessary but not sufficient" or missing-prop/identity hedges to assign 0.4 or 0.7 when a named subject is confirmed present.
Return ONLY valid JSON:
{"confidence": 0.0, "reason": "brief explanation of logical strength"}
\end{lstlisting}

\promptheading{Interaction relevance.}
The text-only judge receives the same clip query, side, visual fact, and reasoning as for Entity, with the dimension set to \texttt{interaction\_or\_spatial\_relation}.
\begin{lstlisting}
Assume the visual fact is true. Score only the target relation, orientation, distance, or contact. Disregard circular arguments and facts introduced only by the reasoning. Treat the full query as the target even when it contains multiple stages.
[Aff/A2] A correct target relation or contact supports inclusion when required by the current stage. One stage can suffice even if later stages are absent. Wrong targets, impossible contact, or a broken relation weaken inclusion.
[Neg/N2] A wrong target, impossible contact, facing away, or having passed the target supports exclusion when it marks a different event or a before/after phase. A missing cue alone is weak unless it identifies a different target or event stage.
For the assigned side: 1.0 decisive relation evidence; 0.7 strong but not decisive; 0.4 weak, indirect, or only a necessary condition; 0.0 irrelevant, circular, invented, or supportive of the opposite side. Wrong-dimension evidence cannot exceed 0.4.
Return ONLY valid JSON: {"confidence":0.0,"reason":"brief explanation of logical strength"}
\end{lstlisting}

\promptheading{Action relevance.}

\begin{lstlisting}
You are a strict text-only logical judge for temporal grounding.
Assume the visual fact is TRUE. Score only slot [A3 | N3] (action_observation).
Do NOT re-verify the video.
Query:<DEBATE_QUERY>
Side's claim:[include | exclude] the disputed clip
Evidence slot: A3|N3
Evidence dimension: action_observation
Visual fact: <visual_fact>
Side's reasoning: <reasoning>
Shared:
- Score ONLY visible action cues, poses, or object manipulations.
- Penalize circular evidence.
- Ignore reasoning that introduces facts not contained in visual_fact.
- Wrong-dimension evidence receives at most 0.4.
[Aff/A3]
- A clip may be valid if it shows one necessary stage of a compound event.
- A visible core action or diagnostic pose can strongly support inclusion.
- One visible sub-action can support inclusion; missing other stages is weak evidence against the affirmative side.
- 1.0 decisive
- 0.7 strong
- 0.4 weak/unclear
- 0.0 irrelevant or supportive of exclusion
[Neg/N3]
- Missing one sub-action is strong only if that action is required at the current boundary, or if the fact shows that the event has not started, has already ended, or is a different event.
- Non-observation or unclear motion is usually weak evidence for exclusion.
- An unrelated or opposite action strongly supports exclusion; a matching core action weakens exclusion.
- 1.0 decisive (before-event / after-event / different / opposite)
- 0.7 strong
- 0.4 weak or based only on non-observation
- 0.0 supportive of inclusion
Return ONLY valid JSON:
{"confidence": 0.0, "reason": "brief explanation of logical strength"}
\end{lstlisting}

\promptheading{Continuity relevance.}

\begin{lstlisting}
You are a text-only logical judge for temporal continuity.
Assume visual_fact is TRUE; do NOT re-verify the video.
Query: <ORIGINAL_QUERY>
Consensus: [<CONSENSUS_START>, <CONSENSUS_END>]
Disputed clip: [<CLIP_START>, <CLIP_END>] s
Claim:
[Aff: INCLUDE -- same query-grounding episode as consensus
| Neg: EXCLUDE -- different query-grounding episode from consensus]
Visual fact:
<visual_fact>
Reasoning:
<reasoning>
Shared:
- Cite only visual_fact and reasoning; do not import query verbs absent from the evidence.
- For the affirmative side, a wrong subject or scene for the query receives a low score even if the wording sounds continuous.
- For a negative camera-cut claim, a clear cut can support EXCLUDE; score according to its clarity.
- For other negative claims, a query-subject phase change is required; bystander or group changes alone receive at most 0.4.
[Aff]
- Step 1: determine subject match. A wrong person, bystander-only evidence, or a different scene receives 0.4, or 0.0 if it directly contradicts INCLUDE.
- Step 2: if the subject matches:
  1.0 decisive carry-over; 0.7 named subject plus a concrete continuing phase; 0.4 generic "same scene" or "no break"; 0.0 break or reset
- Do NOT assign 0.7 for continuity involving other people while the query subject is absent or unclear.
- visual_fact is often a template; score using both reasoning and subject match.
[Neg]
- Camera cut:
  1.0 obvious; 0.7 clear; 0.4 vague mention only
- If the evidence does not describe a cut, a query-subject phase break is required for a score of 0.7 or higher.
- Micro changes in grip, posture, or framing, or group-only changes, receive 0.4.
- Evidence arguing for continuity receives 0.0.
Return ONLY valid JSON:
{"confidence": 0.7, "reason": "1-2 sentences tied to visual_fact and reasoning only"}
\end{lstlisting}

\subsection{Vanilla Debate Baseline}

Vanilla Debate performs free-form debate over complete upstream proposals. Under the two-proposal setting, two advocates are assigned to defend Proposal A and Proposal B, respectively. After an opening round and a cross-rebuttal round, a holistic judge selects one valid combination of the candidate start and end timestamps. Unlike VERDICT, Vanilla Debate does not use predefined evidence perspectives or separate Reliability and Relevance scoring.

\promptheading{Round 1: Opening argument.}

The two advocates use the same prompt, with \texttt{<ASSIGNED\_PROPOSAL>} instantiated as either \texttt{A} or \texttt{B}.

\begin{lstlisting}
You are an advocate in a debate over temporal grounding.
Query: <QUERY>
Proposal A:
Start = <PROPOSAL_A_START> seconds
End   = <PROPOSAL_A_END> seconds
Proposal B:
Start = <PROPOSAL_B_START> seconds
End   = <PROPOSAL_B_END> seconds
You are assigned to defend Proposal <ASSIGNED_PROPOSAL>.
Using only the provided video frames and their timestamps:
1. Explain why the assigned start timestamp is reasonable.
2. Explain why the assigned end timestamp is reasonable.
3. Identify weaknesses in the competing proposal.
4. Use concrete video observations with timestamps whenever possible.
5. Do not assume access to the ground-truth interval.
6. Do not invent events or observations that are not visible.
7. You may acknowledge local uncertainty, but maintain your assigned position.
This is a free-form debate. Do not organize the response using predefined Entity, Action, Relation, or Continuity categories.
Return:
START DEFENSE:
END DEFENSE:
CRITIQUE OF COMPETING PROPOSAL:
FINAL POSITION:
\end{lstlisting}

\promptheading{Round 2: Cross-rebuttal.}

In the second round, each advocate receives both opening arguments and responds to the strongest competing claims.

\begin{lstlisting}
You are continuing a temporal-grounding debate.
You defend Proposal <ASSIGNED_PROPOSAL>.
Your opening argument: <OWN_ROUND_1_ARGUMENT>
The competing advocate's opening argument:
<COMPETING_ROUND_1_ARGUMENT>
Re-examine the video frames and respond to the strongest competing arguments.
Requirements:
- Address the competing claims about both the start and end timestamps.
- Distinguish visually supported observations from unsupported interpretations.
- Do not use or assume ground truth.
- Do not introduce new timestamps.
- You may acknowledge that the competing proposal is locally reasonable, but maintain a final position on the assigned proposal.
- Use free-form reasoning without predefined evidence perspectives.
Return:
START REBUTTAL:
END REBUTTAL:
RESPONSE TO COMPETING EVIDENCE:
FINAL DEFENSE:
\end{lstlisting}

\promptheading{Debate transcript.}

The outputs from both rounds are concatenated into the following transcript before being provided to the judge. The display order of Advocates A and B may be randomized.

\begin{lstlisting}
[Advocate A - Round 1] <ADVOCATE_A_ROUND_1>
[Advocate B - Round 1] <ADVOCATE_B_ROUND_1>
[Advocate A - Round 2] <ADVOCATE_A_ROUND_2>
[Advocate B - Round 2] <ADVOCATE_B_ROUND_2>
\end{lstlisting}

\promptheading{Holistic judgment.}

The judge receives the query, candidate proposals, video frames, and complete debate transcript. It selects from all legal and deduplicated combinations of the candidate endpoints.

\begin{lstlisting}
You are the neutral LLM-as-a-Judge in a temporal-grounding debate.
Query: <QUERY>
Proposal A:
Start = <PROPOSAL_A_START> seconds
End   = <PROPOSAL_A_END> seconds
Proposal B:
Start = <PROPOSAL_B_START> seconds
End   = <PROPOSAL_B_END> seconds
Candidate endpoint combinations :<VALID_PAIR_LIST>
Debate transcript: <DEBATE_TRANSCRIPT>
Using the video frames, query, and debate transcript, select the single candidate endpoint combination that best localizes the complete queried event.
Important:
- Select exactly one pair_id from the provided list.
- Do not generate a new timestamp.
- The start and end may come from different original proposals.
- A video observation may be correct without uniquely proving the timestamp advocated by a debater; judge whether the arguments support the complete temporal interval.
- Do not assume access to ground truth.
- Make a holistic decision without predefined evidence scoring.
Return JSON only:
{
  "pair_id": "P0",
  "reason": "brief explanation"
}
\end{lstlisting}

A typical candidate list is formatted as follows, where only legal and deduplicated endpoint combinations are retained:

\begin{lstlisting}
P0: [<PROPOSAL_A_START>, <PROPOSAL_A_END>]
P1: [<PROPOSAL_A_START>, <PROPOSAL_B_END>]
P2: [<PROPOSAL_B_START>, <PROPOSAL_A_END>]
P3: [<PROPOSAL_B_START>, <PROPOSAL_B_END>]
\end{lstlisting}

\promptheading{Three-proposal variant.}
With three proposals, an advocate receives all three intervals, critiques both competitors in its opening, and responds to both competing openings in its rebuttal. The transcript places all three openings before the three rebuttals. The judge receives every legal, deduplicated pair formed from the three starts and three ends and returns one listed pair ID with a reason.
\promptheading{Conditional JSON repair for the holistic judge.}
\begin{lstlisting}
Fix the following judge output into valid JSON only.
You may ONLY choose pair_id from this legal list: <LEGAL_PAIR_IDS>
Do not invent timestamps. Do not add extra fields beyond pair_id and reason.
Output JSON only:
{"pair_id":"P0","reason":""}
Raw output:
<RAW_OUTPUT>
\end{lstlisting}

\endgroup

\end{document}